\documentclass[10pt,twocolumn,letterpaper]{article}

\usepackage[pagenumbers]{cvpr} %

\usepackage{xspace}

\definecolor{cvprblue}{rgb}{0.21,0.49,0.74}
\usepackage[pagebackref,breaklinks,colorlinks,allcolors=cvprblue]{hyperref}

\usepackage{xcolor}
\usepackage{colortbl}
\usepackage{pgfplots}
\usepgfplotslibrary{groupplots}
\pgfplotsset{compat=1.17}

\usepackage{enumitem}
\makeatletter
\g@addto@macro\normalsize{%
   \setlength{\dbltextfloatsep}{4pt plus 1pt minus 1pt}%
   \setlength{\dblfloatsep}{4pt plus 1pt minus 1pt}%
  \setlength\abovedisplayskip{3pt plus 1pt minus 1pt}%
  \setlength\belowdisplayskip{3pt plus 1pt minus 1pt}%
  \setlength\abovedisplayshortskip{0pt plus 1pt}%
  \setlength\belowdisplayshortskip{2pt plus 1pt}}
\renewcommand\paragraph{\@startsection{paragraph}{4}{\z@}%
  {4pt \@plus 1pt \@minus 1pt}{-1em}{\normalfont\normalsize\bfseries}}
\makeatother

\setlist{nosep}
\def\confName{CVPR}
\def\confYear{2027}

\title{MirR3R: Enabling \underline{Mir}ror \underline{R}eflection Understanding \\ in Feed-Forward \underline{3}D \underline{R}econstruction}

\author{Sk. Sabit Bin Mosaddek\\
Stony Brook University\\
{\tt\small smosaddek@cs.stonybrook.edu}
\and
Jai Nilesh Vasi\\
Stony Brook University\\
{\tt\small jainilesh.vasi@stonybrook.edu}
\and
Akshat Dave\\
Stony Brook University\\
{\tt\small dave@cs.stonybrook.edu}
}

\begin{document}

\twocolumn[{%
  \renewcommand\twocolumn[1][]{#1}%
  \maketitle
  \begin{center}
    \centering
    \captionsetup{type=figure}
    \includegraphics[width=\linewidth]{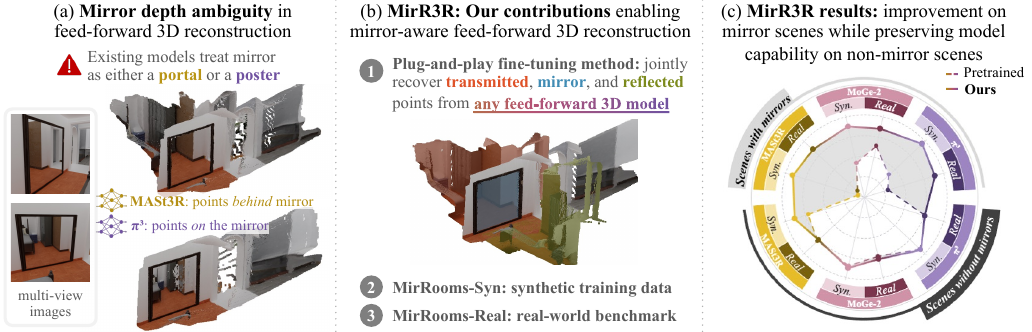}
    \captionof{figure}{\textbf{Mirror-aware feed-forward 3D.} (a) Existing feed-forward 3D models are ambiguous when the multi-view input contains a mirror: they treat it either as a portal (MASt3R~\cite{mast3r_eccv2024}), placing reflected points behind the mirror, or as a poster ($\pi^3$~\cite{pi3_arxiv2025}), placing reflections on its surface. (b) MirR3R makes any feed-forward 3D model mirror-aware by 1) fine-tuning it to output transmitted and mirror points in two passes, with the reflected points derived from them (shown for MASt3R); 2) synthetic data generation for the fine-tuning; and 3) a real-world mirror-scene benchmark. (c) MirR3R improves single-view (MoGe-2~\cite{moge2_arxiv2025}), pair-view (MASt3R), and multi-view ($\pi^3$) 3D models on mirror scenes and keeps their performance on scenes without mirrors, shown here for the inverse of relative depth error (outer is better). }
    \label{fig:teaser}
  \end{center}%
}]

\begin{abstract}
A pixel on a mirror is not one 3D point but three: the mirror surface, the virtual object behind it, and the real object it reflects. Yet feed-forward 3D models output only one point per pixel, so they read the mirror as a portal or as a poster. We introduce MirR3R, a plug-and-play method that makes any feed-forward 3D model mirror-aware through fine-tuning with two-pass inference. The first pass reads the mirror as a portal and predicts the transmitted points behind it. With the mirror masked, the second pass reads it as a poster and predicts the mirror points. Reflecting the transmitted points across the mirror plane gives the reflected points. We build MirRooms-Syn, which procedurally places mirrors in indoor scenes for training, and MirRooms-Real, which scans each real room twice, with the mirror exposed and covered, for evaluation. Across single-view, pair-view, and multi-view models, MirR3R reduces the combined relative depth error by 60--92\% on synthetic and real data, while mostly preserving performance on scenes without mirrors. Project page: \url{https://sa011.github.io/MirR3R/}.
\end{abstract}
    
\vspace{-0.5em}

\section{Introduction} 
\label{sec:intro}
\vspace{-0.25em}

Mirrors make 3D reconstruction from images challenging. A pixel on a diffuse surface maps to a \emph{single} 3D point. But a pixel on a mirror has three possible mappings: a point \emph{on} the mirror surface; a point \emph{behind} the mirror, where the reflected object appears to be; or a point \emph{in front} where the reflected object actually is present. Mirrors are common indoors, so recovering all of these 3D points from mirror pixels matters. A robot needs the mirror points to avoid hitting the mirror, and the reflected points to locate objects it sees only in the mirror. A 3D scanner building a digital twin of a home needs the mirror points to place the mirror on the wall instead of a phantom room behind it.

Feed-forward models have recently become the dominant approach to 3D reconstruction,
  predicting dense geometry from one or more images in a single network pass
~\cite{moge2_arxiv2025,moge3_neurips2026,unik3d_arxiv2025,vggt_cvpr2025,vggtomega_cvpr2026, dust3r_cvpr2024, mast3r_eccv2024, pi3_arxiv2025, da3_arxiv2025, mapanything_arxiv2025}. However, by design, they cannot fully handle mirror pixels because they output \emph{only} one 3D point per pixel of each image. Forced to pick one, they pick inconsistently. In Fig.~\ref{fig:teaser}(a), MASt3R \cite{mast3r_eccv2024} treats the mirror as a \emph{portal}, placing a mirrored room behind the wall, while $\pi^3$ \cite{pi3_arxiv2025} treats it as a \emph{poster}, pasting the reflection onto the mirror. We make any feed-forward model \emph{mirror-aware} by recovering all three points at every mirror pixel without changing its architecture (Fig.~\ref{fig:teaser}(b)).

Our key insight is that the same model can be fine-tuned to read a mirror as either a poster or a portal, depending on whether the mirror is masked in its input. MirR3R is a plug-and-play method that makes any feed-forward 3D model mirror-aware via fine-tuning with two-pass inference. The first pass takes the original images, reads the mirror as a portal, and predicts the points behind it, the \emph{transmitted points}. The second pass masks the mirror in the same images using an off-the-shelf segmentation model~\cite{dam_cvpr2025}; with the reflection removed, the model reads the mirror as a poster and predicts the points on its surface, the \emph{mirror points}. Reflecting the transmitted points across the mirror plane, defined by the mirror points, gives the \emph{reflected points}. MirR3R thus recovers all three points at every mirror pixel (Fig.~\ref{fig:teaser}(b)).

Fine-tuning needs ground truth for both the transmitted and mirror points at every mirror pixel, which no existing dataset provides at scale.
We develop MirRooms-Syn, a synthetic data generator that procedurally places mirrors of varied shapes, sizes, and frames into existing indoor scene datasets and ray-traces the ground-truth mirror and transmitted points. The resulting dataset has 449,969 images from 2108 scenes (25,095 scans) across six real-scan and synthetic indoor datasets, each with camera pose, mirror mask, normal, and mirror and transmitted geometry.

Synthetic data lets us fine-tune at scale, but real scenes feature complex lighting, clutter, and imperfect mirrors. So, we also build MirRooms-Real, a real-world benchmark for evaluation, using an RGB-LiDAR scanner. Since depth sensors miss the mirror surface, we scan each scene twice: once with the mirror exposed, for the transmitted points, and once with it covered by thin wallpaper, for the mirror surface. By reconstructing from both scans with Gaussian splatting~\cite{gaussian_splatting_siggraph2023}, we obtain ground-truth transmitted, mirror, and reflected geometry for 15,824 frames across 8 scenes.

We apply MirR3R to three models that take different number of inputs: MoGe-2~\cite{moge2_arxiv2025} (single-view), MASt3R~\cite{mast3r_eccv2024} (pair-view), and $\pi^3$~\cite{pi3_arxiv2025} (multi-view) (Fig.~\ref{fig:teaser}(c)). Compared to the pretrained model, MirR3R reduces the combined relative depth error by 79\%--92\% on MirRooms-Syn and by 60\%--84\% on MirRooms-Real. On scenes without mirrors, it mostly preserves their accuracy, raising the relative depth error by at most 18\% on NRGB~\cite{azinovic_cvpr2022} and 8\% on 7Scenes~\cite{shotton2013scene}. Compared with Reflect3r~\cite{reflect3r_arxiv2025}, which iteratively optimizes each scene, MirR3R lowers the Chamfer distance of the reflected points by 51--81\% and the angular error of the mirror plane by 79--91\%, while its two forward passes run over 60 times faster.

Our contributions are:
\begin{itemize}
  \item \textbf{Two-pass fine-tuning method, MirR3R} that gives every mirror pixel its mirror, transmitted, and reflected points without changing the model's architecture.
  \item \textbf{Synthetic data generator, MirRooms-Syn} that inserts planar mirrors into indoor scenes and ray-traces mirror and transmitted depth.
  \item \textbf{Real-world evaluation benchmark, MirRooms-Real} of 8 scenes and 15,824 frames with transmitted and mirror depth, built from paired scans with the mirror exposed and covered. 
\end{itemize}

\vspace{-0.5em}
\section{Related Work}
\label{sec:related_work}
\vspace{-0.25em}

\begin{figure*}[t]
  \centering
  \includegraphics[width=\linewidth]{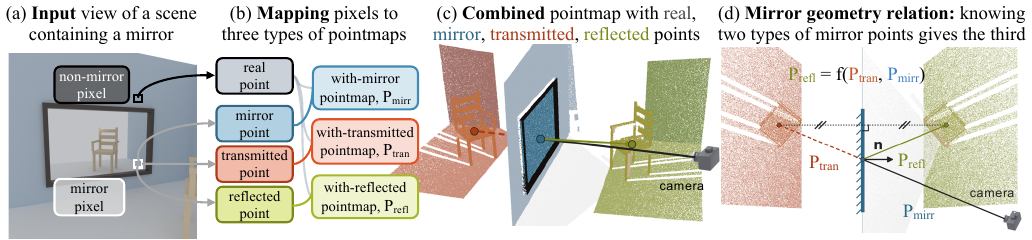}
  \caption{\textbf{Mapping each image to three possible pointmaps and relation between them.} (a) An image with a mirror that shows the reflection of a chair. (b) Each non-mirror pixel maps only to a \emph{real point} (grey). But each mirror pixel can be mapped to three valid points: the \emph{mirror point} (blue) on the mirror surface, the \emph{transmitted point} (orange) behind the mirror, and the \emph{reflected point} (olive). Based on this ambiguity, we define three pointmaps that the image can be mapped to. (c) Combined pointmap with all possible points. (d) Reflected points can be obtained by reflecting transmitted points across the mirror plane. }
  \label{fig:geometry}
\end{figure*}

\paragraph{Multi-view 3D reconstruction.}
Structure from motion~\citep{schoenberger_sfm_cvpr2016} and multi-view stereo~\citep{schoenberger_mvs_eccv2016,mvsnet_eccv2018} match points across views to recover 3D geometry and camera pose. Neural rendering fits a radiance field~\citep{nerf_eccv2020} or 3D Gaussians~\citep{gaussian_splatting_siggraph2023} to each scene. Both rely on a surface looking the same across views. Specular surfaces, such as glossy objects and mirrors, violate this assumption~\citep{verbin2024ref,liu2024mirrorgaussian}. Scenes with mirrors are reconstructed as a virtual scene behind the mirror~\citep{whelan_tog2018_mirror_glass,zeng2023mirror}.

Per-scene methods handle planar mirrors by splitting the scene into transmitted and reflected radiance fields~\citep{nerfren_cvpr2022}, tracing the reflected ray~\citep{zeng2023mirror}, or mirroring the Gaussians across the mirror~\citep{liu2024mirrorgaussian}. For glossy objects, such methods model shading through specular reflectance~\citep{gaussianshader_eccv2024,nero_siggraph2023,verbin2024ref,nerfcasting_arxiv2024,envidr_iccv2023,ye2024gsdr}. All of these methods need many posed views, often a mirror mask, and minutes to hours of optimization per scene. MirR3R applies similar geometric constraints of mirror reflections, but to pointmaps predicted from supervised feed-forward models, with no per-scene fitting.

\paragraph{Feed-forward 3D reconstruction.}
Feed-forward models replace per-scene optimization with direct geometry prediction.
DUSt3R~\citep{dust3r_cvpr2024} regresses a pointmap for each image of an uncalibrated pair, and MASt3R~\citep{mast3r_eccv2024} adds dense feature matching.
Later models take many views in one pass~\citep{vggt_cvpr2025,pi3_arxiv2025,da3_arxiv2025,fast3r_cvpr2025,spann3r_3dv2025,must3r_cvpr2025}, accept camera or depth priors~\citep{mapanything_arxiv2025}, handle dynamic scenes~\citep{monst3r_iclr2025} and low light~\citep{dark3r_cvpr2026}, or keep a persistent state for long sequences~\citep{cut3r_cvpr2025}.
Monocular models predict depth or pointmaps from one image~\citep{moge2_arxiv2025,unik3d_arxiv2025,depthanythingv2_neurips2024,depthpro_iclr2025,metric3dv2_tpami2024}, some by repurposing diffusion models~\citep{marigold_cvpr2024,normal_lotus_arxiv2024}.
These models output one point per pixel, so a mirror pixel gets at most one of its valid points.
Extensions add layers for occluded~\citep{lari_icml2026} or transparent~\citep{layereddepth_arxiv2025} surfaces, or refine depth onto the mirror surface~\citep{mirror3d_cvpr2021,costanzino_tom_iccv2023}, but none recovers both the mirror and the transmitted points.
Closest to us, Reflect3r~\citep{reflect3r_arxiv2025} turns the mirror region of a single image into a second view for DUSt3R, then estimates reflected pointmaps through time-intensitive iterative optimization.
MirR3R instead recovers all mirror, transmitted, and reflected points from just two passes of any feed-forward 3D model, from one or many views, and is more accurate on the reflected points and the mirror plane (Tab.~\ref{tab:reflect}, Fig.~\ref{fig:qual_reflect}).

\paragraph{Indoor scene and mirror datasets.}
Indoor 3D datasets provide real scans~\citep{scannet_cvpr2017,matterport3d_3dv2017,hm3d_neurips2021,arkitscenes_neurips2021} and rendered scenes~\citep{scenenet_iccv2017,front3d_arxiv2020,replica_arxiv2019}, but these scenes rarely contain mirrors and lack complete ground-truth geometry.
MirRooms-Syn leverages six such indoor datasets, inserts planar mirrors into their scenes using BlenderProc2~\citep{blenderproc2_joss2023,blenderproc_arxiv2019}, and ray-traces the mirror and the transmitted depth.

Real-world 3D benchmarks with mirrors are hard to obtain, since depth sensors such as LiDARs do not return the actual depth of the mirror~\citep{whelan_tog2018_mirror_glass,mirror3d_cvpr2021}.
Mirror and glass datasets therefore give masks~\citep{mirrornet_iccv2019,pmd_cvpr2020,pdnet_cvpr2021}, used to train mirror segmentation models~\citep{dam_cvpr2025}, reflection labels on LiDAR points~\citep{ref3d_3dv2024}, or relative depth layers behind glass~\citep{layereddepth_arxiv2025}.
Benchmarks with mirror depth annotate the mirror plane~\citep{mirror3d_cvpr2021} or paint the surface before capture~\citep{booster_tpami2024}, and ignore the transmitted/reflected depth. MirRooms-Real provides ground-truth mirror and transmitted depth in real scenes for evaluation by scanning each scene with the mirror exposed and covered using an RGB-LiDAR scanner.

\vspace{-0.5em}

\section{MirR3R Methodology}
\label{sec:method}
\vspace{-0.25em}

\begin{figure*}[t]
  \centering
  \includegraphics[width=\linewidth]{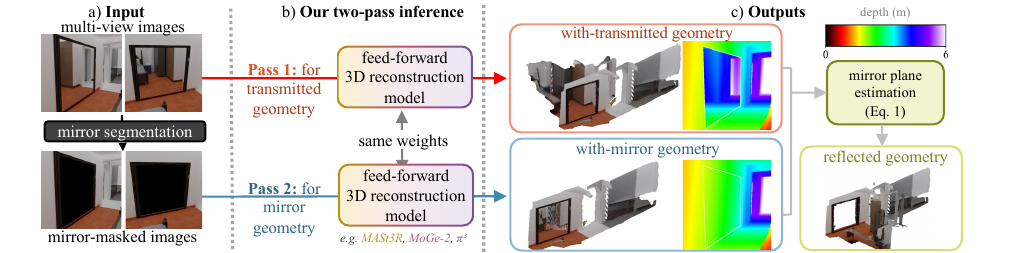}
  \caption{\textbf{MirR3R pipeline.} (a) The input is multiple images from different views. Using an off-the-shelf mirror segmentation model~\citep{dam_cvpr2025}, we obtain mirror-masked images. (b) MirR3R runs the same feed-forward model twice with the same weights. Pass 1 takes the original views and predicts the transmitted geometry. Pass 2 takes the mirror-masked images and predicts mirror geometry. Examples of feed-forward models include MoGe-2, MASt3R, and $\pi^3$. (c) The two passes give the pointmap and depth map for the transmitted and mirror surface geometry on mirror pixels; we derive the reflected pointmap from them (Eq.~\ref{eq:reflect}). Shown here using MASt3R as the base model. 
 }
  \label{fig:pipeline}
\end{figure*}

\subsection{Feed-forward 3D reconstruction models}
\label{subsec:ffmodels}

\paragraph{Generalized framework.} Feed-forward 3D reconstruction models can be described by a common structure. Given $N$ multi-view images $I^i \in \mathbb{R}^{H \times W \times 3}, i \in [1,N]$, the model predicts 3D outputs $O^i$ for every view. Depending on the model, the 3D outputs can be pointmaps $P^i \in \mathbb{R}^{H \times W \times 3}$, depth maps $D^i \in \mathbb{R}^{H \times W}$, camera poses $T^i \in \mathbb{R}^{4 \times 4}$, confidence maps $C^i \in \mathbb{R}^{H \times W}$, or other attributes such as feature maps or scale.
We write any such model $f_\theta$ as,
$\{O^i\}_{i=1}^{N} = f_\theta(\{I^i\}_{i=1}^{N})$.

\paragraph{Representative feed-forward models.} We experiment with three models that differ in $N$ and $O^i$: 1) MoGe-2~\cite{moge2_arxiv2025} is monocular and predicts a pointmap in the camera coordinate frame and a metric scale. 2) MASt3R~\cite{mast3r_eccv2024} takes an image pair and predicts both pointmaps in the frame of the first image, along with confidence maps and feature maps for matching. 3) $\pi^3$~\cite{pi3_arxiv2025} takes an arbitrary number of views and predicts a pointmap in each view's camera frame, along with confidence maps and camera poses. 
MirR3R applies to all three models without any change to their architecture.

\paragraph{One-to-one pixel-to-point mapping.} Feed-forward 3D models rely on the assumption that each pixel maps to \emph{exactly} one 3D point. For each pixel $u$ in the image $I^i$, these models output exactly one 3D point $P^i(u)$ and depth $D^i(u)$, based on the first surface point the camera ray through $u$ meets. Pixels lying on a mirror break this assumption. 

\subsection{Geometry of mirror-aware 3D reconstruction}
\label{subsec:ambiguities}

\paragraph{Three possible points for each mirror pixel.} A mirror pixel can be mapped to \emph{three} possible valid 3D points (Fig.~\ref{fig:geometry}): on the mirror (mirror point), behind the mirror (transmitted point), and reflected in front of the mirror (reflected point). On the other hand, non-mirror pixels map to a single real point. Thus, each image $I$ can be mapped to three possible pointmaps---the non-mirror pixels have the same one-to-one mapping, while the mirror pixels map to mirror, transmitted, or reflected points (Fig.~\ref{fig:geometry}(b)).

\textit{1) With-mirror pointmap \texorpdfstring{($P^i_{\text{mirr}}$)}{(P\^{}i\_mirr)}} assigns the mirror pixel to the 3D point \emph{on} the mirror where the camera ray through that pixel intersects the mirror plane. This pointmap treats the mirror as an opaque surface, like a poster. 

\textit{2) With-transmitted pointmap \texorpdfstring{($P^i_{\text{tran}}$)}{(P\^{}i\_tran)}} assigns the mirror pixel to the virtual point \emph{behind} the mirror that the camera ray appears to be coming from. This pointmap treats the mirror as a portal, with a virtual copy of the reflected scene behind the mirror. 

\textit{3) With-reflected pointmap \texorpdfstring{($P^i_{\text{refl}}$)}{(P\^{}i\_refl)}} assigns the mirror pixel to the real point \emph{in front} of the mirror, obtained by intersecting the reflected ray with the real object. Unlike the mirror and transmitted pointmaps, the reflected points do not lie on the camera ray, making it challenging to directly predict from feed-forward 3D models.

\paragraph{Geometric relation between the pointmaps.}
At a mirror pixel, $P^i_{\text{tran}}$ and $P^i_{\text{refl}}$ are mirror images of each other across the mirror plane (Fig.~\ref{fig:geometry}(d)). This plane passes through the mirror point $P^i_{\text{mirr}}$ with surface normal $N^i_{\text{mirr}}$,
\begin{equation}
  P^i_{\text{refl}} = P^i_{\text{tran}} - 2\big((P^i_{\text{tran}} - P^i_{\text{mirr}})^{\top} N^i_{\text{mirr}}\big)\, N^i_{\text{mirr}}.
  \label{eq:reflect}
\end{equation}
At a non-mirror pixel, all three pointmaps coincide. Since the mirror normal $N^i_{\text{mirr}}$ can be estimated from the with-mirror pointmap $P^i_{\text{mirr}}$ (Sec.~\ref{subsec:arch} and App.~\ref{sec:supp_mirr3r}), the transmitted and mirror pointmaps together determine the reflected pointmap. 

\subsection{MirR3R architecture}
\label{subsec:arch}

MirR3R is a fine-tuning-based approach to resolve mirror depth ambiguity in feed-forward 3D models (Fig.~\ref{fig:pipeline}). As these models output only one point per pixel (Sec.~\ref{subsec:ffmodels}), we run the same model twice with the same weights, changing only the input. The first pass predicts the with-transmitted pointmaps $P^i_{\text{tran}}$ from the original images, and the second pass predicts the with-mirror pointmaps $P^i_{\text{mirr}}$ from the mirror-masked images. From the with-mirror and with-transmitted pointmaps, we can calculate the with-reflected pointmaps $P^i_{\text{refl}}$ from Eq.~\ref{eq:reflect}. Using this two-pass inference method, we can fine-tune any feed-forward 3D model to become mirror-aware. 

\paragraph{Choice of predicted pointmaps.} We chose to predict the with-transmitted and with-mirror pointmaps because both are closer to what feed-forward models assume, as they both lie on the camera ray through the pixel and satisfy multi-view consistency. We compare alternative ways to condition the model on the mirror mask in App.~\ref{sec:supp_ablation}.

\paragraph{Mirror masking.} MirR3R requires a mirror mask $M^i_{\text{mirr}} \in \{0,1\}^{H \times W}$, defined as $1$ for the mirror pixels of image $I^i$. As mirror segmentation is a semantic task, we leverage dedicated models~\citep{mirrornet_iccv2019,pmd_cvpr2020,dam_cvpr2025} for this, while $f_\theta$ handles the geometry task of mirror-aware 3D reconstruction.

\begin{figure*}[t]
  \centering
  \includegraphics[width=\linewidth]{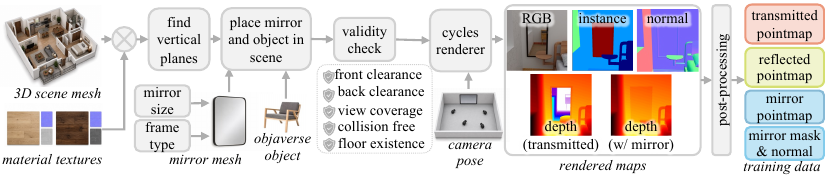}
  \caption{\textbf{MirRooms-Syn: Synthetic data generation pipeline.} We sample indoor scenes and material textures from scene datasets, select mirror assets with different shapes and frames, and place them on candidate walls, optionally with Objaverse~\cite{deitke2023objaverse} objects in front. Invalid placements are pruned with validity checks. We render the scene with BlenderProc2~\cite{blenderproc2_joss2023} to get RGB, one-bounce depth, mirror masks, and mirror normals, and use secondary ray casting to obtain the transmitted and mirror pointmaps for training MirR3R.}
  \label{fig:train_data}
\end{figure*}

\paragraph{Two-pass inference.} Both passes use the feed-forward model $f_\theta$ on all $N$ views. \emph{Pass~1} takes the original images and predicts the with-transmitted geometry, $\{O^i_{\text{tran}}\}_{i=1}^{N} = f_\theta\big(\{I^i\}_{i=1}^{N}\big)$.
This pass does not rely on the mirror mask, as mirror pixels already appear as a portal (Sec.~\ref{subsec:ambiguities}).
\emph{Pass~2} takes the mirror-masked images $\tilde{I}^i = (1 - M^i_{\text{mirr}}) \odot I^i$ and predicts the with-mirror geometry, $\{O^i_{\text{mirr}}\}_{i=1}^{N} = f_\theta\big(\{\tilde{I}^i\}_{i=1}^{N}\big)$. Masking removes the reflection, and the model sees the mirror as an opaque surface. 

\paragraph{With-reflected pointmap computation.}  
We first estimate the mirror normal $N^i_{\text{mirr}}$ from $P^i_{\text{mirr}}(u)$ by fitting a plane to the mirror points (details in App.~\ref{sec:supp_mirr3r}).
With the normal estimated, Eq.~\ref{eq:reflect} reflects $P^i_{\text{tran}}(u)$ across the mirror plane to give $P^i_{\text{refl}}(u)$.

\paragraph{Training procedure.} We fine-tune $f_\theta$ with the two-pass inference using the ground-truth mirror masks. Each pass uses the model's original loss $\mathcal{L}_f$~\citep{moge2_arxiv2025,mast3r_eccv2024,pi3_arxiv2025}, with the with-transmitted/with-mirror geometry as the target,
\begin{equation}
  \mathcal{L}_{\text{tran}} = \mathcal{L}_f\big(O_{\text{tran}}, O^{\text{gt}}_{\text{tran}}\big), \quad
  \mathcal{L}_{\text{mirr}} = \mathcal{L}_f\big(O_{\text{mirr}}, O^{\text{gt}}_{\text{mirr}}\big).
\end{equation}

\textit{Confidence weighting.} To prevent the model from ignoring the mirror pixels by down-weighting their confidence values, we use different confidence regularization weights for mirror and non-mirror pixels, $\alpha_{\text{mirr}}$ and $\alpha_{\text{real}}$ (App.~\ref{sec:supp_mirr3r}).

\textit{Normal loss.} We also supervise the estimated normal as, 
\begin{equation}
  \mathcal{L}_{\text{normal}} = \sum_{i,u:\,M^i_{\text{mirr}}(u)=1} \Big(1 - \big|N^i_{\text{mirr}}(u)^{\top} N^{i,\text{gt}}_{\text{mirr}}(u)\big|\Big).
\end{equation}

\textit{Total loss.} We combine the losses with separate weights,
\begin{equation}
  \mathcal{L} = \lambda_{t}\,\mathcal{L}_{\text{tran}} + \lambda_{m}\,\mathcal{L}_{\text{mirr}} + \lambda_{n}\,\mathcal{L}_{\text{normal}}.
\end{equation}
Implementation details are in App.~\ref{sec:supp_mirr3r}.

\vspace{-0.5em}
\section{MirRooms-Syn: Synthetic Data Generation}
\label{sec:train_data}
\vspace{-0.25em}

Training MirR3R requires large-scale data with ground-truth pointmaps, depth maps, mirror masks, and normal maps, including correct transmitted and mirror pointmaps at mirror pixels; no existing data provides this. Mirrors are rare in real and synthetic indoor datasets, and when they appear, the ground truth for mirror, transmitted, and reflected 3D points can be noisy or missing. Our synthetic data generation addresses both by procedurally inserting mirrors of various shapes and frames into existing indoor scenes and ray tracing the required pointmaps (Fig.~\ref{fig:train_data}).

\paragraph{Scene selection.} We start from indoor scene datasets that provide a scene point cloud or mesh. We cover real-world scans from Matterport3D~\cite{matterport3d_3dv2017}, HM3D~\cite{hm3d_neurips2021} and ARKitScenes~\cite{arkitscenes_neurips2021} and synthetic scenes from 3D-FRONT~\cite{front3d_arxiv2020}, SceneNet~\cite{scenenet_iccv2017} and Replica~\cite{replica_arxiv2019}. 
\paragraph{Mirror selection.} We use perfectly specular planar mirrors in rectangular, circular, oval, and random shapes, with mirror and frame assets from BlenderKit~\cite{blenderkit} and MirrorVerse~\citep{mirrorverse_arxiv2024}, and randomly add or remove the frame.
\paragraph{Mirror and object placement.} We place mirrors with BlenderProc2~\citep{blenderproc2_joss2023} on vertical surfaces, such as walls and cabinets, rejecting placements that intersect or are occluded by existing objects. For each placement, we randomize the mirror size and check the reflections for sufficient scene coverage. For 3D-FRONT and SceneNet, we sample scene materials from CC0Textures~\citep{cc0textures}. We also place Objaverse~\cite{deitke2023objaverse} objects in front of the mirrors, seen both directly and in the reflection, which diversifies the dataset.
\paragraph{Rendering procedure.} We render each augmented scene with BlenderProc2~\citep{blenderproc2_joss2023} using the Cycles path tracer. For every view, we record the RGB image, camera pose, mirror mask, mirror normal, and one-bounce depth map, i.e., the depth to the first surface hit. 
We also add a secondary-ray pass, which casts a ray from the hit point on the mirror along the reflected direction and records the depth to the first intersection. Adding this secondary-ray distance to the one-bounce depth yields the transmitted depth for mirror pixels, which is then converted to a pointmap using the camera intrinsics and pose.
MirRooms-Syn contains 449,969 images from 25,095 scans of 2,108 scenes, split by scene into train, validation, and test sets (Tab.~\ref{tab:supp_syn_split}). Additional details of the generation pipeline and dataset statistics are in App.~\ref{sec:supp_syn}.

\vspace{-0.5em}
\section{MirRooms-Real: Real-World Benchmark}
\label{sec:real_eval}
\vspace{-0.25em}
\label{sec:real_output}

\begin{figure*}[t]
  \centering
  \includegraphics[width=\linewidth]{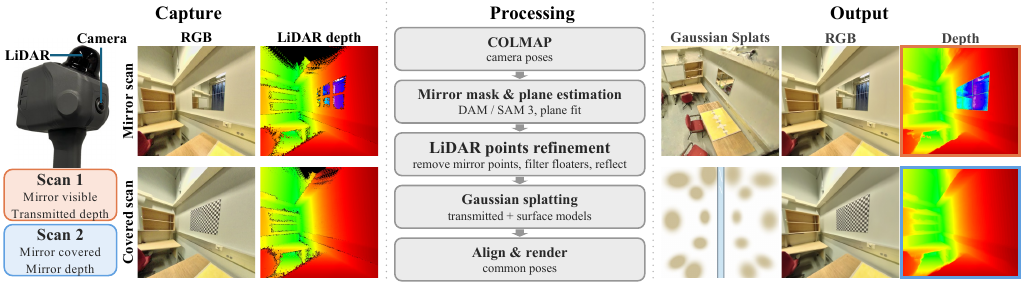}
  \caption{\textbf{MirRooms-Real: Real-world benchmark creation.} \emph{Capture:} we scan each room twice with an RGB-LiDAR scanner on a tripod, once with the mirror exposed and once with it covered. \emph{Processing:} we estimate camera poses with COLMAP, estimate the mirror mask and plane, refine the LiDAR points, reconstruct transmitted and surface models with Gaussian splatting, and align them to common poses. \emph{Output:} RGB images with transmitted and mirror depth for every pose. 
  }
  \label{fig:eval_data}
\end{figure*}

\begin{table*}[!t]
  \centering
  \scriptsize
  \setlength{\tabcolsep}{2pt}
  \resizebox{\textwidth}{!}{%
  \begin{tabular}{@{}l ccc ccc ccc ccc ccc ccc ccc ccc@{}}
    \toprule
    & \multicolumn{12}{c}{MirRooms-Syn} & \multicolumn{12}{c}{MirRooms-Real} \\
    \cmidrule(lr){2-13} \cmidrule(l){14-25}
    & \multicolumn{3}{c}{Real point} & \multicolumn{3}{c}{Mirror point} & \multicolumn{3}{c}{Transmitted point} & \multicolumn{3}{c}{Combined} & \multicolumn{3}{c}{Real point} & \multicolumn{3}{c}{Mirror point} & \multicolumn{3}{c}{Transmitted point} & \multicolumn{3}{c}{Combined} \\
    \cmidrule(lr){2-4} \cmidrule(lr){5-7} \cmidrule(lr){8-10} \cmidrule(lr){11-13} \cmidrule(lr){14-16} \cmidrule(lr){17-19} \cmidrule(lr){20-22} \cmidrule(l){23-25}
    Model & Chamfer$\downarrow$ & Rel$_p$$\downarrow$ & NC$\uparrow$ & Chamfer$\downarrow$ & Rel$_p$$\downarrow$ & NC$\uparrow$ & Chamfer$\downarrow$ & Rel$_p$$\downarrow$ & NC$\uparrow$ & Chamfer$\downarrow$ & Rel$_p$$\downarrow$ & NC$\uparrow$ & Chamfer$\downarrow$ & Rel$_p$$\downarrow$ & NC$\uparrow$ & Chamfer$\downarrow$ & Rel$_p$$\downarrow$ & NC$\uparrow$ & Chamfer$\downarrow$ & Rel$_p$$\downarrow$ & NC$\uparrow$ & Chamfer$\downarrow$ & Rel$_p$$\downarrow$ & NC$\uparrow$ \\
    \midrule
    \multicolumn{1}{@{}l}{\makebox[0pt][l]{\emph{Monocular (MoGe-2)}}} & \multicolumn{12}{c}{$0\%$\,{\color[RGB]{249,253,203}\rule{3pt}{5pt}}{\color[RGB]{238,248,187}\rule{3pt}{5pt}}{\color[RGB]{227,243,173}\rule{3pt}{5pt}}{\color[RGB]{212,237,163}\rule{3pt}{5pt}}{\color[RGB]{197,230,154}\rule{3pt}{5pt}}{\color[RGB]{180,223,149}\rule{3pt}{5pt}}{\color[RGB]{161,215,147}\rule{3pt}{5pt}}{\color[RGB]{141,206,144}\rule{3pt}{5pt}}{\color[RGB]{119,195,139}\rule{3pt}{5pt}}{\color[RGB]{97,184,133}\rule{3pt}{5pt}}{\color[RGB]{88,170,126}\rule{3pt}{5pt}}{\color[RGB]{80,156,119}\rule{3pt}{5pt}}\,$120\%$} & \multicolumn{12}{c}{$0\%$\,{\color[RGB]{249,253,203}\rule{3pt}{5pt}}{\color[RGB]{238,248,187}\rule{3pt}{5pt}}{\color[RGB]{227,243,173}\rule{3pt}{5pt}}{\color[RGB]{212,237,163}\rule{3pt}{5pt}}{\color[RGB]{197,230,154}\rule{3pt}{5pt}}{\color[RGB]{180,223,149}\rule{3pt}{5pt}}{\color[RGB]{161,215,147}\rule{3pt}{5pt}}{\color[RGB]{141,206,144}\rule{3pt}{5pt}}{\color[RGB]{119,195,139}\rule{3pt}{5pt}}{\color[RGB]{97,184,133}\rule{3pt}{5pt}}{\color[RGB]{88,170,126}\rule{3pt}{5pt}}{\color[RGB]{80,156,119}\rule{3pt}{5pt}}\,$81\%$} \\
    \hspace{1em}Pretrained & \cellcolor[RGB]{255,255,210}0.311 & \cellcolor[RGB]{255,255,210}0.137 & \cellcolor[RGB]{255,255,210}0.901 & \cellcolor[RGB]{255,255,210}0.227 & \cellcolor[RGB]{255,255,210}0.079 & \cellcolor[RGB]{255,255,210}0.880 & \cellcolor[RGB]{255,255,210}2.459 & \cellcolor[RGB]{255,255,210}0.344 & \cellcolor[RGB]{255,255,210}0.408 & \cellcolor[RGB]{255,255,210}0.434 & \cellcolor[RGB]{255,255,210}0.129 & \cellcolor[RGB]{255,255,210}0.864 & \cellcolor[RGB]{255,255,210}1.075 & \cellcolor[RGB]{255,255,210}1.598 & \cellcolor[RGB]{255,255,210}0.803 & \cellcolor[RGB]{255,255,210}0.134 & \cellcolor[RGB]{255,255,210}0.248 & \cellcolor[RGB]{255,255,210}0.704 & \cellcolor[RGB]{255,255,210}2.532 & \cellcolor[RGB]{255,255,210}0.631 & \cellcolor[RGB]{255,255,210}0.578 & \cellcolor[RGB]{255,255,210}1.028 & \cellcolor[RGB]{255,255,210}0.921 & \cellcolor[RGB]{255,255,210}0.753 \\
    \hspace{1em}Pre-2Pass & \cellcolor[RGB]{255,255,210}0.311 & \cellcolor[RGB]{255,255,210}0.137 & \cellcolor[RGB]{255,255,210}0.901 & \cellcolor[RGB]{191,228,150}0.116 & \cellcolor[RGB]{181,223,149}0.036 & \cellcolor[RGB]{242,250,193}0.983 & \cellcolor[RGB]{255,255,210}2.459 & \cellcolor[RGB]{255,255,210}0.344 & \cellcolor[RGB]{255,255,210}0.408 & \cellcolor[RGB]{253,254,207}0.425 & \cellcolor[RGB]{251,253,204}0.124 & \cellcolor[RGB]{254,254,208}0.875 & \cellcolor[RGB]{255,255,210}1.075 & \cellcolor[RGB]{255,255,210}1.598 & \cellcolor[RGB]{255,255,210}0.803 & \cellcolor[RGB]{98,184,133}0.048 & \cellcolor[RGB]{116,193,138}0.103 & \cellcolor[RGB]{184,225,150}0.954 & \cellcolor[RGB]{255,255,210}2.532 & \cellcolor[RGB]{255,255,210}0.631 & \cellcolor[RGB]{255,255,210}0.578 & \cellcolor[RGB]{252,254,206}1.011 & \cellcolor[RGB]{249,253,203}0.890 & \cellcolor[RGB]{243,250,194}0.807 \\
    \hspace{1em}\textbf{MirR3R} & \cellcolor[RGB]{126,198,140}0.057 & \cellcolor[RGB]{138,204,143}0.032 & \cellcolor[RGB]{247,252,199}0.967 & \cellcolor[RGB]{130,200,141}0.045 & \cellcolor[RGB]{124,197,140}0.014 & \cellcolor[RGB]{240,249,190}0.997 & \cellcolor[RGB]{111,191,137}0.279 & \cellcolor[RGB]{118,194,138}0.050 & \cellcolor[RGB]{76,149,115}0.898 & \cellcolor[RGB]{122,196,139}0.071 & \cellcolor[RGB]{138,204,143}0.030 & \cellcolor[RGB]{242,250,193}0.964 & \cellcolor[RGB]{85,165,123}0.283 & \cellcolor[RGB]{94,181,132}0.548 & \cellcolor[RGB]{235,246,183}0.902 & \cellcolor[RGB]{77,150,115}0.026 & \cellcolor[RGB]{94,181,131}0.084 & \cellcolor[RGB]{170,219,148}0.990 & \cellcolor[RGB]{76,149,115}0.480 & \cellcolor[RGB]{98,184,133}0.228 & \cellcolor[RGB]{186,225,150}0.780 & \cellcolor[RGB]{81,158,119}0.236 & \cellcolor[RGB]{98,184,133}0.333 & \cellcolor[RGB]{221,240,169}0.902 \\
    \hspace{1em}FT-Tran & \cellcolor[RGB]{217,217,217}0.057 & \cellcolor[RGB]{217,217,217}0.032 & \cellcolor[RGB]{217,217,217}0.967 & \cellcolor[RGB]{217,217,217}- & \cellcolor[RGB]{217,217,217}- & \cellcolor[RGB]{217,217,217}- & \cellcolor[RGB]{217,217,217}0.267 & \cellcolor[RGB]{217,217,217}0.049 & \cellcolor[RGB]{217,217,217}0.900 & \cellcolor[RGB]{217,217,217}- & \cellcolor[RGB]{217,217,217}- & \cellcolor[RGB]{217,217,217}- & \cellcolor[RGB]{217,217,217}0.272 & \cellcolor[RGB]{217,217,217}0.525 & \cellcolor[RGB]{217,217,217}0.905 & \cellcolor[RGB]{217,217,217}- & \cellcolor[RGB]{217,217,217}- & \cellcolor[RGB]{217,217,217}- & \cellcolor[RGB]{217,217,217}0.480 & \cellcolor[RGB]{217,217,217}0.227 & \cellcolor[RGB]{217,217,217}0.778 & \cellcolor[RGB]{217,217,217}- & \cellcolor[RGB]{217,217,217}- & \cellcolor[RGB]{217,217,217}- \\
    \hspace{1em}FT-Mirror & \cellcolor[RGB]{217,217,217}0.044 & \cellcolor[RGB]{217,217,217}0.020 & \cellcolor[RGB]{217,217,217}0.975 & \cellcolor[RGB]{217,217,217}0.043 & \cellcolor[RGB]{217,217,217}0.013 & \cellcolor[RGB]{217,217,217}0.996 & \cellcolor[RGB]{217,217,217}- & \cellcolor[RGB]{217,217,217}- & \cellcolor[RGB]{217,217,217}- & \cellcolor[RGB]{217,217,217}- & \cellcolor[RGB]{217,217,217}- & \cellcolor[RGB]{217,217,217}- & \cellcolor[RGB]{217,217,217}0.042 & \cellcolor[RGB]{217,217,217}0.080 & \cellcolor[RGB]{217,217,217}0.927 & \cellcolor[RGB]{217,217,217}0.059 & \cellcolor[RGB]{217,217,217}0.121 & \cellcolor[RGB]{217,217,217}0.933 & \cellcolor[RGB]{217,217,217}- & \cellcolor[RGB]{217,217,217}- & \cellcolor[RGB]{217,217,217}- & \cellcolor[RGB]{217,217,217}- & \cellcolor[RGB]{217,217,217}- & \cellcolor[RGB]{217,217,217}- \\
    \midrule
    \multicolumn{1}{@{}l}{\makebox[0pt][l]{\emph{Pair (MASt3R)}}} & \multicolumn{12}{c}{$0\%$\,{\color[RGB]{249,253,203}\rule{3pt}{5pt}}{\color[RGB]{238,248,187}\rule{3pt}{5pt}}{\color[RGB]{227,243,173}\rule{3pt}{5pt}}{\color[RGB]{212,237,163}\rule{3pt}{5pt}}{\color[RGB]{197,230,154}\rule{3pt}{5pt}}{\color[RGB]{180,223,149}\rule{3pt}{5pt}}{\color[RGB]{161,215,147}\rule{3pt}{5pt}}{\color[RGB]{141,206,144}\rule{3pt}{5pt}}{\color[RGB]{119,195,139}\rule{3pt}{5pt}}{\color[RGB]{97,184,133}\rule{3pt}{5pt}}{\color[RGB]{88,170,126}\rule{3pt}{5pt}}{\color[RGB]{80,156,119}\rule{3pt}{5pt}}\,$110\%$} & \multicolumn{12}{c}{$0\%$\,{\color[RGB]{249,253,203}\rule{3pt}{5pt}}{\color[RGB]{238,248,187}\rule{3pt}{5pt}}{\color[RGB]{227,243,173}\rule{3pt}{5pt}}{\color[RGB]{212,237,163}\rule{3pt}{5pt}}{\color[RGB]{197,230,154}\rule{3pt}{5pt}}{\color[RGB]{180,223,149}\rule{3pt}{5pt}}{\color[RGB]{161,215,147}\rule{3pt}{5pt}}{\color[RGB]{141,206,144}\rule{3pt}{5pt}}{\color[RGB]{119,195,139}\rule{3pt}{5pt}}{\color[RGB]{97,184,133}\rule{3pt}{5pt}}{\color[RGB]{88,170,126}\rule{3pt}{5pt}}{\color[RGB]{80,156,119}\rule{3pt}{5pt}}\,$96\%$} \\
    \hspace{1em}Pretrained & \cellcolor[RGB]{255,255,210}0.148 & \cellcolor[RGB]{255,255,210}0.090 & \cellcolor[RGB]{255,255,210}0.876 & \cellcolor[RGB]{255,255,210}0.861 & \cellcolor[RGB]{255,255,210}0.399 & \cellcolor[RGB]{255,255,210}0.475 & \cellcolor[RGB]{255,255,210}0.803 & \cellcolor[RGB]{255,255,210}0.206 & \cellcolor[RGB]{255,255,210}0.668 & \cellcolor[RGB]{255,255,210}0.264 & \cellcolor[RGB]{255,255,210}0.133 & \cellcolor[RGB]{255,255,210}0.813 & \cellcolor[RGB]{255,255,210}0.221 & \cellcolor[RGB]{255,255,210}0.640 & \cellcolor[RGB]{255,255,210}0.786 & \cellcolor[RGB]{255,255,210}0.308 & \cellcolor[RGB]{255,255,210}0.583 & \cellcolor[RGB]{255,255,210}0.484 & \cellcolor[RGB]{255,255,210}0.488 & \cellcolor[RGB]{255,255,210}0.269 & \cellcolor[RGB]{255,255,210}0.728 & \cellcolor[RGB]{255,255,210}0.256 & \cellcolor[RGB]{255,255,210}0.460 & \cellcolor[RGB]{255,255,210}0.730 \\
    \hspace{1em}Pre-2Pass & \cellcolor[RGB]{255,255,210}0.148 & \cellcolor[RGB]{255,255,210}0.090 & \cellcolor[RGB]{255,255,210}0.876 & \cellcolor[RGB]{93,179,131}0.080 & \cellcolor[RGB]{93,179,130}0.037 & \cellcolor[RGB]{85,165,123}0.950 & \cellcolor[RGB]{255,255,210}0.803 & \cellcolor[RGB]{255,255,210}0.206 & \cellcolor[RGB]{255,255,210}0.668 & \cellcolor[RGB]{219,240,167}0.190 & \cellcolor[RGB]{213,237,164}0.091 & \cellcolor[RGB]{247,252,199}0.868 & \cellcolor[RGB]{255,255,210}0.221 & \cellcolor[RGB]{255,255,210}0.640 & \cellcolor[RGB]{255,255,210}0.786 & \cellcolor[RGB]{158,213,147}0.143 & \cellcolor[RGB]{149,209,146}0.250 & \cellcolor[RGB]{154,212,146}0.751 & \cellcolor[RGB]{255,255,210}0.488 & \cellcolor[RGB]{255,255,210}0.269 & \cellcolor[RGB]{255,255,210}0.728 & \cellcolor[RGB]{240,249,189}0.227 & \cellcolor[RGB]{235,247,183}0.395 & \cellcolor[RGB]{244,250,195}0.789 \\
    \hspace{1em}\textbf{MirR3R} & \cellcolor[RGB]{144,207,145}0.048 & \cellcolor[RGB]{140,205,144}0.027 & \cellcolor[RGB]{243,250,193}0.965 & \cellcolor[RGB]{88,170,126}0.029 & \cellcolor[RGB]{87,169,125}0.011 & \cellcolor[RGB]{76,149,115}0.998 & \cellcolor[RGB]{123,197,140}0.188 & \cellcolor[RGB]{110,190,136}0.037 & \cellcolor[RGB]{205,234,159}0.911 & \cellcolor[RGB]{120,195,139}0.059 & \cellcolor[RGB]{114,192,137}0.026 & \cellcolor[RGB]{233,246,180}0.963 & \cellcolor[RGB]{228,244,174}0.178 & \cellcolor[RGB]{201,232,156}0.423 & \cellcolor[RGB]{251,253,204}0.812 & \cellcolor[RGB]{87,169,125}0.045 & \cellcolor[RGB]{93,179,131}0.121 & \cellcolor[RGB]{76,149,115}0.950 & \cellcolor[RGB]{255,253,206}0.499 & \cellcolor[RGB]{253,254,207}0.265 & \cellcolor[RGB]{254,255,209}0.732 & \cellcolor[RGB]{227,243,173}0.204 & \cellcolor[RGB]{201,232,156}0.304 & \cellcolor[RGB]{236,247,184}0.831 \\
    \hspace{1em}FT-Tran & \cellcolor[RGB]{217,217,217}0.047 & \cellcolor[RGB]{217,217,217}0.027 & \cellcolor[RGB]{217,217,217}0.966 & \cellcolor[RGB]{217,217,217}- & \cellcolor[RGB]{217,217,217}- & \cellcolor[RGB]{217,217,217}- & \cellcolor[RGB]{217,217,217}0.192 & \cellcolor[RGB]{217,217,217}0.041 & \cellcolor[RGB]{217,217,217}0.901 & \cellcolor[RGB]{217,217,217}- & \cellcolor[RGB]{217,217,217}- & \cellcolor[RGB]{217,217,217}- & \cellcolor[RGB]{217,217,217}0.162 & \cellcolor[RGB]{217,217,217}0.376 & \cellcolor[RGB]{217,217,217}0.815 & \cellcolor[RGB]{217,217,217}- & \cellcolor[RGB]{217,217,217}- & \cellcolor[RGB]{217,217,217}- & \cellcolor[RGB]{217,217,217}0.494 & \cellcolor[RGB]{217,217,217}0.254 & \cellcolor[RGB]{217,217,217}0.720 & \cellcolor[RGB]{217,217,217}- & \cellcolor[RGB]{217,217,217}- & \cellcolor[RGB]{217,217,217}- \\
    \hspace{1em}FT-Mirror & \cellcolor[RGB]{217,217,217}0.036 & \cellcolor[RGB]{217,217,217}0.016 & \cellcolor[RGB]{217,217,217}0.973 & \cellcolor[RGB]{217,217,217}0.024 & \cellcolor[RGB]{217,217,217}0.009 & \cellcolor[RGB]{217,217,217}0.995 & \cellcolor[RGB]{217,217,217}- & \cellcolor[RGB]{217,217,217}- & \cellcolor[RGB]{217,217,217}- & \cellcolor[RGB]{217,217,217}- & \cellcolor[RGB]{217,217,217}- & \cellcolor[RGB]{217,217,217}- & \cellcolor[RGB]{217,217,217}0.064 & \cellcolor[RGB]{217,217,217}0.123 & \cellcolor[RGB]{217,217,217}0.849 & \cellcolor[RGB]{217,217,217}0.051 & \cellcolor[RGB]{217,217,217}0.116 & \cellcolor[RGB]{217,217,217}0.922 & \cellcolor[RGB]{217,217,217}- & \cellcolor[RGB]{217,217,217}- & \cellcolor[RGB]{217,217,217}- & \cellcolor[RGB]{217,217,217}- & \cellcolor[RGB]{217,217,217}- & \cellcolor[RGB]{217,217,217}- \\
    \midrule
    \multicolumn{1}{@{}l}{\makebox[0pt][l]{\emph{Multi-view ($\pi^3$)}}} & \multicolumn{12}{c}{$0\%$\,{\color[RGB]{249,253,203}\rule{3pt}{5pt}}{\color[RGB]{238,248,187}\rule{3pt}{5pt}}{\color[RGB]{227,243,173}\rule{3pt}{5pt}}{\color[RGB]{212,237,163}\rule{3pt}{5pt}}{\color[RGB]{197,230,154}\rule{3pt}{5pt}}{\color[RGB]{180,223,149}\rule{3pt}{5pt}}{\color[RGB]{161,215,147}\rule{3pt}{5pt}}{\color[RGB]{141,206,144}\rule{3pt}{5pt}}{\color[RGB]{119,195,139}\rule{3pt}{5pt}}{\color[RGB]{97,184,133}\rule{3pt}{5pt}}{\color[RGB]{88,170,126}\rule{3pt}{5pt}}{\color[RGB]{80,156,119}\rule{3pt}{5pt}}\,$98\%$} & \multicolumn{12}{c}{$0\%$\,{\color[RGB]{249,253,203}\rule{3pt}{5pt}}{\color[RGB]{238,248,187}\rule{3pt}{5pt}}{\color[RGB]{227,243,173}\rule{3pt}{5pt}}{\color[RGB]{212,237,163}\rule{3pt}{5pt}}{\color[RGB]{197,230,154}\rule{3pt}{5pt}}{\color[RGB]{180,223,149}\rule{3pt}{5pt}}{\color[RGB]{161,215,147}\rule{3pt}{5pt}}{\color[RGB]{141,206,144}\rule{3pt}{5pt}}{\color[RGB]{119,195,139}\rule{3pt}{5pt}}{\color[RGB]{97,184,133}\rule{3pt}{5pt}}{\color[RGB]{88,170,126}\rule{3pt}{5pt}}{\color[RGB]{80,156,119}\rule{3pt}{5pt}}\,$92\%$} \\
    \hspace{1em}Pretrained & \cellcolor[RGB]{255,255,210}0.167 & \cellcolor[RGB]{255,255,210}0.077 & \cellcolor[RGB]{255,255,210}0.898 & \cellcolor[RGB]{255,255,210}0.488 & \cellcolor[RGB]{255,255,210}0.278 & \cellcolor[RGB]{255,255,210}0.699 & \cellcolor[RGB]{255,255,210}1.592 & \cellcolor[RGB]{255,255,210}0.298 & \cellcolor[RGB]{255,255,210}0.566 & \cellcolor[RGB]{255,255,210}0.340 & \cellcolor[RGB]{255,255,210}0.116 & \cellcolor[RGB]{255,255,210}0.843 & \cellcolor[RGB]{255,255,210}0.445 & \cellcolor[RGB]{255,255,210}0.543 & \cellcolor[RGB]{255,255,210}0.825 & \cellcolor[RGB]{255,255,210}0.208 & \cellcolor[RGB]{255,255,210}0.515 & \cellcolor[RGB]{255,255,210}0.561 & \cellcolor[RGB]{255,255,210}1.180 & \cellcolor[RGB]{255,255,210}0.451 & \cellcolor[RGB]{255,255,210}0.609 & \cellcolor[RGB]{255,255,210}0.517 & \cellcolor[RGB]{255,255,210}0.499 & \cellcolor[RGB]{255,255,210}0.727 \\
    \hspace{1em}Pre-2Pass & \cellcolor[RGB]{255,255,210}0.167 & \cellcolor[RGB]{255,255,210}0.077 & \cellcolor[RGB]{255,255,210}0.898 & \cellcolor[RGB]{82,160,121}0.043 & \cellcolor[RGB]{82,160,121}0.024 & \cellcolor[RGB]{206,234,159}0.922 & \cellcolor[RGB]{255,255,210}1.592 & \cellcolor[RGB]{255,255,210}0.298 & \cellcolor[RGB]{255,255,210}0.566 & \cellcolor[RGB]{238,248,187}0.297 & \cellcolor[RGB]{221,241,169}0.089 & \cellcolor[RGB]{251,253,204}0.870 & \cellcolor[RGB]{255,255,210}0.445 & \cellcolor[RGB]{255,255,210}0.543 & \cellcolor[RGB]{255,255,210}0.825 & \cellcolor[RGB]{93,180,131}0.051 & \cellcolor[RGB]{156,212,147}0.248 & \cellcolor[RGB]{158,213,147}0.848 & \cellcolor[RGB]{255,255,210}1.180 & \cellcolor[RGB]{255,255,210}0.451 & \cellcolor[RGB]{255,255,210}0.609 & \cellcolor[RGB]{247,251,199}0.487 & \cellcolor[RGB]{239,248,189}0.445 & \cellcolor[RGB]{243,250,194}0.787 \\
    \hspace{1em}\textbf{MirR3R} & \cellcolor[RGB]{88,171,127}0.025 & \cellcolor[RGB]{93,179,131}0.015 & \cellcolor[RGB]{243,250,194}0.975 & \cellcolor[RGB]{76,149,115}0.011 & \cellcolor[RGB]{77,149,115}0.007 & \cellcolor[RGB]{185,225,150}0.995 & \cellcolor[RGB]{81,157,119}0.113 & \cellcolor[RGB]{83,162,122}0.029 & \cellcolor[RGB]{132,201,142}0.930 & \cellcolor[RGB]{84,163,122}0.034 & \cellcolor[RGB]{87,168,125}0.015 & \cellcolor[RGB]{234,246,182}0.972 & \cellcolor[RGB]{82,160,121}0.061 & \cellcolor[RGB]{153,211,146}0.255 & \cellcolor[RGB]{255,253,207}0.810 & \cellcolor[RGB]{76,149,115}0.016 & \cellcolor[RGB]{82,159,120}0.069 & \cellcolor[RGB]{156,212,147}0.852 & \cellcolor[RGB]{120,195,139}0.414 & \cellcolor[RGB]{163,215,147}0.230 & \cellcolor[RGB]{227,243,173}0.726 & \cellcolor[RGB]{92,178,130}0.123 & \cellcolor[RGB]{135,203,143}0.201 & \cellcolor[RGB]{240,249,190}0.802 \\
    \hspace{1em}FT-Tran & \cellcolor[RGB]{217,217,217}0.026 & \cellcolor[RGB]{217,217,217}0.015 & \cellcolor[RGB]{217,217,217}0.975 & \cellcolor[RGB]{217,217,217}- & \cellcolor[RGB]{217,217,217}- & \cellcolor[RGB]{217,217,217}- & \cellcolor[RGB]{217,217,217}0.110 & \cellcolor[RGB]{217,217,217}0.028 & \cellcolor[RGB]{217,217,217}0.933 & \cellcolor[RGB]{217,217,217}- & \cellcolor[RGB]{217,217,217}- & \cellcolor[RGB]{217,217,217}- & \cellcolor[RGB]{217,217,217}0.056 & \cellcolor[RGB]{217,217,217}0.238 & \cellcolor[RGB]{217,217,217}0.822 & \cellcolor[RGB]{217,217,217}- & \cellcolor[RGB]{217,217,217}- & \cellcolor[RGB]{217,217,217}- & \cellcolor[RGB]{217,217,217}0.396 & \cellcolor[RGB]{217,217,217}0.219 & \cellcolor[RGB]{217,217,217}0.739 & \cellcolor[RGB]{217,217,217}- & \cellcolor[RGB]{217,217,217}- & \cellcolor[RGB]{217,217,217}- \\
    \hspace{1em}FT-Mirror & \cellcolor[RGB]{217,217,217}0.020 & \cellcolor[RGB]{217,217,217}0.008 & \cellcolor[RGB]{217,217,217}0.982 & \cellcolor[RGB]{217,217,217}0.010 & \cellcolor[RGB]{217,217,217}0.004 & \cellcolor[RGB]{217,217,217}0.996 & \cellcolor[RGB]{217,217,217}- & \cellcolor[RGB]{217,217,217}- & \cellcolor[RGB]{217,217,217}- & \cellcolor[RGB]{217,217,217}- & \cellcolor[RGB]{217,217,217}- & \cellcolor[RGB]{217,217,217}- & \cellcolor[RGB]{217,217,217}0.022 & \cellcolor[RGB]{217,217,217}0.060 & \cellcolor[RGB]{217,217,217}0.850 & \cellcolor[RGB]{217,217,217}0.011 & \cellcolor[RGB]{217,217,217}0.045 & \cellcolor[RGB]{217,217,217}0.899 & \cellcolor[RGB]{217,217,217}- & \cellcolor[RGB]{217,217,217}- & \cellcolor[RGB]{217,217,217}- & \cellcolor[RGB]{217,217,217}- & \cellcolor[RGB]{217,217,217}- & \cellcolor[RGB]{217,217,217}- \\
    \bottomrule
  \end{tabular}}
  \caption{\textbf{MirR3R enables accurate mirror-aware pointmap prediction on synthetic and real indoor datasets with mirrors.} Real is from non-mirror pixels. Mirror and Transmitted are the points on the mirror surface and behind it, respectively, and Combined averages the three, weighted by the number of points. FT-Tran/Mirror are single-target models only predicting transmitted/mirror points. Colors show the percentage improvement over the Pretrained model. FT-Tran/Mirror are shown in gray as each is a ceiling for the baselines that predict two targets; targets not predicted are marked "-". MirR3R improves on both the synthetic and the real dataset and is close to the single-target models.}
  \label{tab:pointmap}
\end{table*}

Our synthetic data enables training MirR3R at scale, but real scenes contain complex lighting, clutter, and noisy mirrors.
So we build MirRooms-Real, a real-world benchmark used only for evaluation.
Mirror properties are hard to measure: at a mirror, depth sensors measure the transmitted depth but not the mirror surface, and the transmitted points measured are sparse and noisy~\citep{mirror3d_cvpr2021,whelan_tog2018_mirror_glass}.
We address this with RGB and LiDAR scans of each mirror, captured with and without an opaque cover over the mirror.
We then reconstruct both scans with a mirror-aware Gaussian splatting approach (Fig.~\ref{fig:eval_data}).
The benchmark has 8 scenes with mirrors of different sizes and shapes, totaling 15,824 frames with mirrors (examples in Figs.~\ref{fig:supp_real_examples_1} and~\ref{fig:supp_real_examples_2}). %

\paragraph{Data capture and pre-processing.}
\label{sec:real_capture}
For each scene, we place a mirror and capture multiple views with an RGB-LiDAR scanner, 3DMakerpro Raven~\cite{raven3dmakerpro}, mounted on a tripod with a wheeled dolly.
We take \emph{two scans}: a \emph{mirror} scan with the mirror in place, where the LiDAR provides the transmitted points, and a \emph{covered} scan with the mirror covered by a thin checkerboard wallpaper, which captures the mirror surface points.
We estimate camera poses with COLMAP~\citep{schoenberger_sfm_cvpr2016} and align the two scans using FPFH~\cite{rusu2009fast} and RANSAC~\cite{fischler1981random}.

\paragraph{Mirror mask and plane estimation.}
\label{sec:real_plane}
We initialize the mirror mask with DAM~\cite{dam_cvpr2025} or SAM 3~\cite{sam3_iclr2026}, whichever agrees better with the LiDAR geometry, and refine it iteratively.
Each round labels the LiDAR points with the current mask, aligns the scans with robust point-to-plane ICP~\cite{chen1992object} on the non-mirror points, fits the mirror plane, and recalculates the mask; we repeat until the mask stops changing.

\paragraph{Scene reconstruction.}
\label{sec:real_recon}
We reconstruct each scan with Gaussian splatting~\cite{gaussian_splatting_siggraph2023}, using the LiDAR points as initialization and depth supervision.
For the transmitted scan, we remove the LiDAR points on the mirror surface.
Since the points behind the mirror are sparse and noisy, we reflect the real points through the mirror plane and use them as extra depth targets inside the mirror mask, following MirrorGaussian~\cite{liu2024mirrorgaussian}.
After a first fit, we remove LiDAR points that the model sees through in several views and fit again.

\paragraph{Ground-truth rendering.}

We render the ground truth at poses close to the captured ones, to avoid extrapolating to novel views.
At each pose, we render the transmitted depth from the mirror-scan reconstruction and the mirror depth from the covered-scan reconstruction, which gives two ground-truth points for every pixel in the mirror region.
Each frame also comes with the RGB image, the mirror mask, the camera pose, and the mirror plane.

\par\medskip\noindent Additional processing details and visual examples of the benchmark are in App.~\ref{sec:supp_real}, and its validation is in App.~\ref{sec:supp_validation}.
\section{Experiments}
\label{sec:experiment}
\begin{figure*}[!t]
  \centering
  \includegraphics[width=\linewidth]{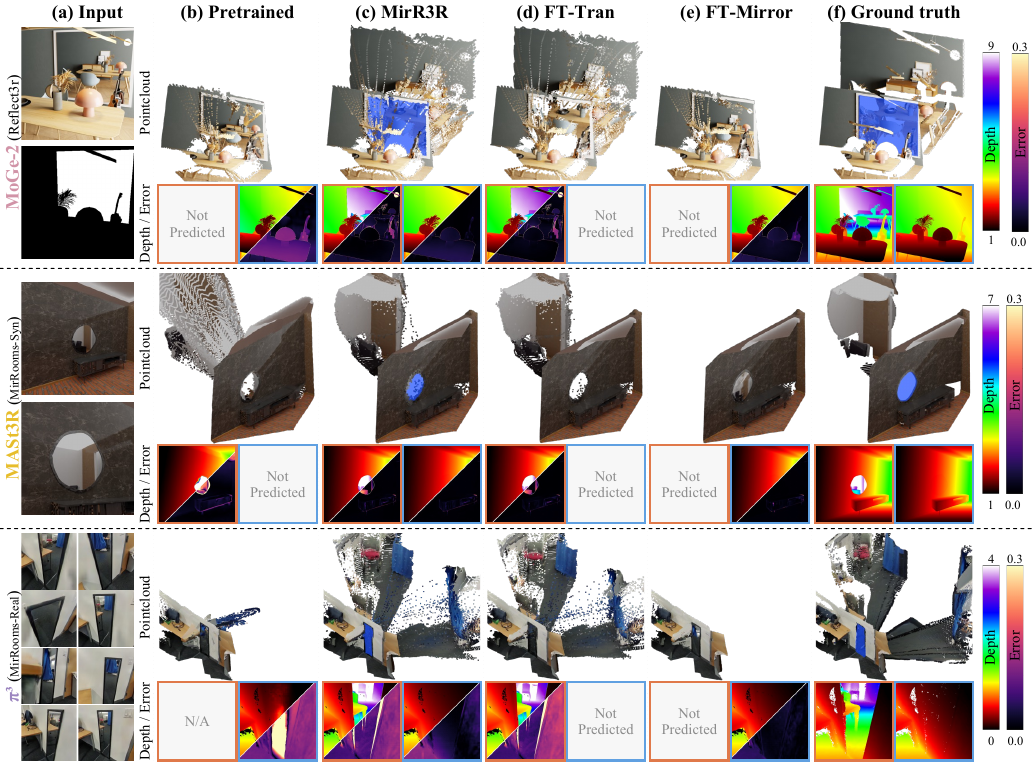}
  \caption{\textbf{Qualitative results on mirror scenes.} Each row shows one base model on a scene from a different dataset: (a) input, (b) Pretrained, (c) MirR3R, (d) FT-Tran, (e) FT-Mirror, (f) ground truth. FT-Tran and FT-Mirror are single-target models fine-tuned for the transmitted and the mirror points. We show the point cloud and the depth and error maps of the transmitted (left, orange) and mirror (right, blue) points. Pretrained models place the reflection behind the mirror or paste it onto a flat plane, while MirR3R has low error on both.}
  \label{fig:qual1}
\end{figure*}

\subsection{Evaluation details}
\paragraph{Baselines.} We apply MirR3R to fine-tune MoGe-2~\citep{moge2_arxiv2025}, MASt3R~\citep{mast3r_eccv2024}, and $\pi^3$~\cite{pi3_arxiv2025}, each initialized from its default pretrained checkpoint. For each, we evaluate five variants: 1) \emph{Pretrained}: the original released weights.
2) \emph{Pretrained-2Pass (Pre-2Pass)}: the pretrained model with our two-pass inference and the ground-truth mirror mask, without fine-tuning.
3) \emph{MirR3R}: our method; a single fine-tuned model that predicts both with-transmitted and with-mirror pointmaps.
4) \emph{Fine-tuned-Transmitted (FT-Tran)}: the original architecture and losses, fine-tuned on our synthetic data to predict only the transmitted pointmap, a ceiling for MirR3R on transmitted points. 5) \emph{Fine-tuned-Mirror (FT-Mirror)}: like FT-Tran, but predicting the mirror pointmap. We also compare with Reflect3r~\cite{reflect3r_arxiv2025} on the reflected pointmap and mirror plane.

\paragraph{Datasets.} We fine-tune on our MirRooms-Syn dataset (Sec.~\ref{sec:train_data}). We evaluate on the held-out test split of MirRooms-Syn and the entire MirRooms-Real benchmark (Sec.~\ref{sec:real_eval}). To check that mirror-awareness does not hurt general reconstruction capability, we also use two synthetic benchmarks without mirrors: MirRooms-Syn with mirrors removed (Rooms-Syn) and NRGB~\citep{azinovic_cvpr2022}, as well as the real benchmark 7Scenes~\citep{shotton2013scene,glocker2013real}. For the reflected pointmap, we additionally use Reflect3r's synthetic dataset~\citep{reflect3r_arxiv2025}.

\paragraph{Metrics.} We evaluate the real points (the non-mirror points) and the mirror-region points separately. On mirror pixels, we evaluate two sets of points, the transmitted and the mirror points. We also report combined metrics, the average of the real, transmitted, and mirror point metrics weighted by their number of points. For pointmap evaluation, we report Chamfer distance, the relative per-pixel point error (Rel$_p$) and normal consistency (NC)~\citep{pi3_arxiv2025,moge2_arxiv2025,azinovic_cvpr2022}. For the depth maps, we report the relative per-pixel depth error (Rel$_d$), $\delta_1$ ($< 1.25$) and root mean square error (RMSE). 
For the reflected points, we report Combined metrics, averaged over the real and reflected points and weighted by their number. For the mirror plane, we report the depth mean absolute error and the normal mean angular error. 
\paragraph{Alignment.} We follow the $\pi^3$ evaluation~\citep{pi3_arxiv2025} and align each prediction to the ground truth before computing the metrics. For points, we use Umeyama alignment~\citep{umeyama_pami1991} followed by ICP~\citep{besl_pami1992}, and for depth maps, we align each depth map with a scale factor using the median depth.

\subsection{Results}

 \begin{table}[t!]
  \centering
  \scriptsize
  \setlength{\tabcolsep}{6pt}
  \resizebox{\columnwidth}{!}{%
  \begin{tabular}{@{}l ccc ccc@{}}
    \toprule
    & \multicolumn{3}{c}{MirRooms-Syn} & \multicolumn{3}{c}{MirRooms-Real} \\
    \cmidrule(lr){2-4} \cmidrule(l){5-7}
    \makebox[9em][l]{Model} & Rel$_d$$\downarrow$ & $\delta_1$$\uparrow$ & RMSE$\downarrow$ & Rel$_d$$\downarrow$ & $\delta_1$$\uparrow$ & RMSE$\downarrow$ \\
    \midrule
    \multicolumn{1}{@{}l}{\makebox[0pt][l]{\emph{Monocular (MoGe-2)}}} & \multicolumn{6}{c}{$0\%$\,{\color[RGB]{249,253,203}\rule{3pt}{5pt}}{\color[RGB]{238,248,187}\rule{3pt}{5pt}}{\color[RGB]{227,243,173}\rule{3pt}{5pt}}{\color[RGB]{212,237,163}\rule{3pt}{5pt}}{\color[RGB]{197,230,154}\rule{3pt}{5pt}}{\color[RGB]{180,223,149}\rule{3pt}{5pt}}{\color[RGB]{161,215,147}\rule{3pt}{5pt}}{\color[RGB]{141,206,144}\rule{3pt}{5pt}}{\color[RGB]{119,195,139}\rule{3pt}{5pt}}{\color[RGB]{97,184,133}\rule{3pt}{5pt}}{\color[RGB]{88,170,126}\rule{3pt}{5pt}}{\color[RGB]{80,156,119}\rule{3pt}{5pt}}\,$+79\%$} \\
    \hspace{1em}Pretrained & \cellcolor[RGB]{255,255,210}0.114 & \cellcolor[RGB]{255,255,210}0.844 & \cellcolor[RGB]{255,255,210}0.752 & \cellcolor[RGB]{255,255,210}0.362 & \cellcolor[RGB]{255,255,210}0.621 & \cellcolor[RGB]{255,255,210}1.582 \\
    \hspace{1em}Pre-2Pass & \cellcolor[RGB]{237,248,186}0.102 & \cellcolor[RGB]{253,254,207}0.854 & \cellcolor[RGB]{245,251,198}0.711 & \cellcolor[RGB]{224,242,171}0.297 & \cellcolor[RGB]{240,249,190}0.675 & \cellcolor[RGB]{254,255,209}1.571 \\
    \hspace{1em}\textbf{MirR3R} & \cellcolor[RGB]{76,149,116}0.024 & \cellcolor[RGB]{226,243,172}0.987 & \cellcolor[RGB]{78,153,118}0.173 & \cellcolor[RGB]{106,189,136}0.146 & \cellcolor[RGB]{196,229,154}0.808 & \cellcolor[RGB]{160,215,147}0.901 \\
    \midrule
    \multicolumn{1}{@{}l}{\makebox[0pt][l]{\emph{Pair (MASt3R)}}} & \multicolumn{6}{c}{$0\%$\,{\color[RGB]{249,253,203}\rule{3pt}{5pt}}{\color[RGB]{238,248,187}\rule{3pt}{5pt}}{\color[RGB]{227,243,173}\rule{3pt}{5pt}}{\color[RGB]{212,237,163}\rule{3pt}{5pt}}{\color[RGB]{197,230,154}\rule{3pt}{5pt}}{\color[RGB]{180,223,149}\rule{3pt}{5pt}}{\color[RGB]{161,215,147}\rule{3pt}{5pt}}{\color[RGB]{141,206,144}\rule{3pt}{5pt}}{\color[RGB]{119,195,139}\rule{3pt}{5pt}}{\color[RGB]{97,184,133}\rule{3pt}{5pt}}{\color[RGB]{88,170,126}\rule{3pt}{5pt}}{\color[RGB]{80,156,119}\rule{3pt}{5pt}}\,$+90\%$} \\
    \hspace{1em}Pretrained & \cellcolor[RGB]{255,255,210}0.184 & \cellcolor[RGB]{255,255,210}0.837 & \cellcolor[RGB]{255,255,210}0.929 & \cellcolor[RGB]{255,255,210}0.885 & \cellcolor[RGB]{255,255,210}0.594 & \cellcolor[RGB]{255,255,210}1.261 \\
    \hspace{1em}Pre-2Pass & \cellcolor[RGB]{145,208,145}0.083 & \cellcolor[RGB]{242,250,193}0.908 & \cellcolor[RGB]{187,226,151}0.574 & \cellcolor[RGB]{118,194,139}0.316 & \cellcolor[RGB]{217,239,167}0.734 & \cellcolor[RGB]{202,232,157}0.866 \\
    \hspace{1em}\textbf{MirR3R} & \cellcolor[RGB]{76,149,116}0.018 & \cellcolor[RGB]{228,244,175}0.986 & \cellcolor[RGB]{85,165,124}0.172 & \cellcolor[RGB]{83,162,122}0.148 & \cellcolor[RGB]{190,227,152}0.813 & \cellcolor[RGB]{197,230,154}0.832 \\
    \midrule
    \multicolumn{1}{@{}l}{\makebox[0pt][l]{\emph{Multi-view ($\pi^3$)}}} & \multicolumn{6}{c}{$0\%$\,{\color[RGB]{249,253,203}\rule{3pt}{5pt}}{\color[RGB]{238,248,187}\rule{3pt}{5pt}}{\color[RGB]{227,243,173}\rule{3pt}{5pt}}{\color[RGB]{212,237,163}\rule{3pt}{5pt}}{\color[RGB]{197,230,154}\rule{3pt}{5pt}}{\color[RGB]{180,223,149}\rule{3pt}{5pt}}{\color[RGB]{161,215,147}\rule{3pt}{5pt}}{\color[RGB]{141,206,144}\rule{3pt}{5pt}}{\color[RGB]{119,195,139}\rule{3pt}{5pt}}{\color[RGB]{97,184,133}\rule{3pt}{5pt}}{\color[RGB]{88,170,126}\rule{3pt}{5pt}}{\color[RGB]{80,156,119}\rule{3pt}{5pt}}\,$+92\%$} \\
    \hspace{1em}Pretrained & \cellcolor[RGB]{255,255,210}0.119 & \cellcolor[RGB]{255,255,210}0.870 & \cellcolor[RGB]{255,255,210}0.806 & \cellcolor[RGB]{255,255,210}0.701 & \cellcolor[RGB]{255,255,210}0.658 & \cellcolor[RGB]{255,255,210}1.393 \\
    \hspace{1em}Pre-2Pass & \cellcolor[RGB]{184,225,150}0.071 & \cellcolor[RGB]{248,252,201}0.911 & \cellcolor[RGB]{221,241,169}0.629 & \cellcolor[RGB]{103,187,135}0.208 & \cellcolor[RGB]{227,243,173}0.783 & \cellcolor[RGB]{223,241,170}1.100 \\
    \hspace{1em}\textbf{MirR3R} & \cellcolor[RGB]{76,149,116}0.010 & \cellcolor[RGB]{234,246,182}0.994 & \cellcolor[RGB]{86,166,124}0.141 & \cellcolor[RGB]{84,162,122}0.110 & \cellcolor[RGB]{204,233,158}0.861 & \cellcolor[RGB]{169,218,148}0.747 \\
    \bottomrule
  \end{tabular}}
  \caption{\textbf{Mirror-aware depth prediction on our mirror datasets.} We report depth metrics averaged over the real, mirror, and transmitted points,
  for the same baselines as in Tab.~\ref{tab:pointmap}. MirR3R improves on both the synthetic and the real datasets. \vspace{-0em}}
  \label{tab:depthmap}
\end{table}

\paragraph{Mirror scenes.} 
 Pretrained models misread mirror regions as a virtual scene behind the mirror (Fig.~\ref{fig:qual1}(b), MASt3R) or as a textured plane (MoGe-2). The single-target fine-tuned models (FT-Tran/FT-Mirror) use their own target but have no output for the other. A single MirR3R model predicts both the transmitted and mirror points, with low error in both the mirror and real regions.
 On the mirror points, MirR3R reduces the Chamfer distance by 80--98\% on MirRooms-Syn and 81--92\% on MirRooms-Real (Tab.~\ref{tab:pointmap}).
 Pre-2Pass improves the mirror points but leaves the transmitted points unchanged, so the mask alone without fine-tuning is not enough. For the transmitted points, MirR3R improves MoGe-2 and $\pi^3$ by 65--93\%, and comes close to the single-target ceilings FT-Tran and FT-Mirror. Depth follows the same trend (Tab.~\ref{tab:depthmap}): Combined Rel$_d$ drops by 79--92\% (synthetic) and 60--84\% (real).

\begin{table}[t]
  \centering
  \scriptsize
  \setlength{\tabcolsep}{3.8pt}
  \begin{tabular}{@{}ll ccc cc@{}}
    \toprule
    & & \multicolumn{3}{c}{Reflected pointmap} & \multicolumn{2}{c}{Mirror plane} \\
    \cmidrule(lr){3-5} \cmidrule(l){6-7}
    Dataset & Method & Chamfer$\downarrow$ & Rel$_p$$\downarrow$ & NC$\uparrow$ & MAE depth$\downarrow$ & MAE deg$\downarrow$ \\
    \midrule
    MirRooms             & Reflect3r        & \cellcolor[RGB]{255,255,210}1.582 & \cellcolor[RGB]{255,255,210}0.814 & \cellcolor[RGB]{255,255,210}0.644 & \cellcolor[RGB]{255,255,210}0.984 & \cellcolor[RGB]{255,255,210}12.50 \\
    (Synthetic)        & Pre-2Pass        & \cellcolor[RGB]{233,246,181}1.370 & \cellcolor[RGB]{255,253,207}0.826 & \cellcolor[RGB]{230,244,176}0.744 & \cellcolor[RGB]{88,171,126}0.143 & \cellcolor[RGB]{113,192,137}3.51 \\
                       & \textbf{MirR3R}           & \cellcolor[RGB]{78,152,117}0.304 & \cellcolor[RGB]{76,149,115}0.145 & \cellcolor[RGB]{208,235,161}0.810 & \cellcolor[RGB]{77,151,116}0.026 & \cellcolor[RGB]{84,162,122}1.19 \\
    \midrule
    MirRooms             & Reflect3r        & \cellcolor[RGB]{255,255,210}3.173 & \cellcolor[RGB]{255,255,210}0.979 & \cellcolor[RGB]{255,255,210}0.517 & \cellcolor[RGB]{255,255,210}1.531 & \cellcolor[RGB]{255,255,210}25.02 \\
    (Real)             & Pre-2Pass        & \cellcolor[RGB]{243,250,194}2.939 & \cellcolor[RGB]{234,246,181}0.850 & \cellcolor[RGB]{247,252,199}0.543 & \cellcolor[RGB]{78,152,116}0.051 & \cellcolor[RGB]{87,169,125}3.41 \\
                       & \textbf{MirR3R}           & \cellcolor[RGB]{143,207,145}1.561 & \cellcolor[RGB]{137,203,143}0.462 & \cellcolor[RGB]{234,246,181}0.585 & \cellcolor[RGB]{76,149,115}0.028 & \cellcolor[RGB]{85,165,123}2.79 \\
    \midrule
    Reflect3r          & Reflect3r        & \cellcolor[RGB]{255,255,210}0.977 & \cellcolor[RGB]{255,255,210}0.394 & \cellcolor[RGB]{255,255,210}0.629 & \cellcolor[RGB]{255,255,210}2.796 & \cellcolor[RGB]{255,255,210}19.00 \\
    (Synthetic)        & Pre-2Pass        & \cellcolor[RGB]{255,254,208}0.986 & \cellcolor[RGB]{243,143,119}0.604 & \cellcolor[RGB]{254,255,209}0.633 & \cellcolor[RGB]{77,151,116}0.074 & \cellcolor[RGB]{102,187,134}4.62 \\
                       & \textbf{MirR3R}           & \cellcolor[RGB]{134,202,142}0.452 & \cellcolor[RGB]{135,203,143}0.184 & \cellcolor[RGB]{235,247,183}0.707 & \cellcolor[RGB]{79,154,118}0.131 & \cellcolor[RGB]{94,182,132}3.99 \\
    \bottomrule
    \noalign{\vskip 3pt}
    \multicolumn{2}{c}{} & \multicolumn{3}{c}{$-53\%$\,{\color[RGB]{243,144,119}\rule{3pt}{5pt}}{\color[RGB]{250,176,134}\rule{3pt}{5pt}}{\color[RGB]{254,206,151}\rule{3pt}{5pt}}{\color[RGB]{254,231,172}\rule{3pt}{5pt}}{\color[RGB]{255,247,197}\rule{3pt}{5pt}}{\color[RGB]{246,251,197}\rule{3pt}{5pt}}{\color[RGB]{226,243,172}\rule{3pt}{5pt}}{\color[RGB]{200,232,156}\rule{3pt}{5pt}}{\color[RGB]{170,219,148}\rule{3pt}{5pt}}{\color[RGB]{137,203,143}\rule{3pt}{5pt}}{\color[RGB]{98,185,133}\rule{3pt}{5pt}}{\color[RGB]{83,161,121}\rule{3pt}{5pt}}\,$+82\%$} & \multicolumn{2}{c}{$0\%$\,{\color[RGB]{242,249,192}\rule{3pt}{5pt}}{\color[RGB]{211,236,162}\rule{3pt}{5pt}}{\color[RGB]{170,219,148}\rule{3pt}{5pt}}{\color[RGB]{121,196,139}\rule{3pt}{5pt}}{\color[RGB]{86,166,124}\rule{3pt}{5pt}}\,$98\%$} \\
  \end{tabular}
  \caption{\textbf{MirR3R outperforms Reflect3r on reflected pointmap and mirror plane estimation.} We compare MirR3R (MoGe-2 base) with Reflect3r~\citep{reflect3r_arxiv2025} on our synthetic and real and Reflect3r's synthetic dataset on reflected and mirror metrics;
  MirR3R improves on all three. 
  Colors show \% improvement over Reflect3r.}
  \label{tab:reflect}
\end{table}

\begin{figure}[t]
  \centering
  \includegraphics[width=\linewidth]{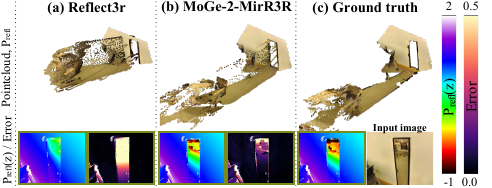}
  \caption{\textbf{Qualitative comparison of the reflected pointmap.} 
  MirR3R outperforms Reflect3r on this scene from our MirRooms-Real dataset on the reflected pointmap and its z-coordinate map.
  }
  \label{fig:qual_reflect}
\end{figure}
\begin{table}[t!]
  \centering
  \scriptsize
  \setlength{\tabcolsep}{2pt}
  \resizebox{\columnwidth}{!}{%
  \begin{tabular}{@{}l ccc ccc ccc@{}}
    \toprule
    & \multicolumn{3}{c}{Rooms-Syn (Synthetic)} & \multicolumn{3}{c}{NRGB (Synthetic)} & \multicolumn{3}{c}{7Scenes (Real)} \\
    \cmidrule(lr){2-4} \cmidrule(lr){5-7} \cmidrule(l){8-10}
    \makebox[9em][l]{Model} & Rel$_d$$\downarrow$ & $\delta_1$$\uparrow$ & RMSE$\downarrow$ & Rel$_d$$\downarrow$ & $\delta_1$$\uparrow$ & RMSE$\downarrow$ & Rel$_d$$\downarrow$ & $\delta_1$$\uparrow$ & RMSE$\downarrow$ \\
    \midrule
    \multicolumn{1}{@{}l}{\makebox[0pt][l]{\emph{Monocular (MoGe-2)}}} & \multicolumn{9}{c}{$-12\%$\,{\color[RGB]{254,217,160}\rule{5pt}{5pt}}{\color[RGB]{254,232,173}\rule{5pt}{5pt}}{\color[RGB]{255,241,187}\rule{5pt}{5pt}}{\color[RGB]{255,250,203}\rule{5pt}{5pt}}{\color[RGB]{249,253,203}\rule{5pt}{5pt}}{\color[RGB]{238,248,187}\rule{5pt}{5pt}}{\color[RGB]{227,243,173}\rule{5pt}{5pt}}{\color[RGB]{212,237,163}\rule{5pt}{5pt}}{\color[RGB]{197,230,154}\rule{5pt}{5pt}}{\color[RGB]{180,223,149}\rule{5pt}{5pt}}{\color[RGB]{161,215,147}\rule{5pt}{5pt}}{\color[RGB]{141,206,144}\rule{5pt}{5pt}}{\color[RGB]{119,195,139}\rule{5pt}{5pt}}{\color[RGB]{97,184,133}\rule{5pt}{5pt}}{\color[RGB]{88,170,126}\rule{5pt}{5pt}}{\color[RGB]{80,156,119}\rule{5pt}{5pt}}\,$+38\%$} \\
    \hspace{1em}Pretrained & \cellcolor[RGB]{255,255,210}0.035 & \cellcolor[RGB]{255,255,210}0.977 & \cellcolor[RGB]{255,255,210}0.149 & \cellcolor[RGB]{255,255,210}0.024 & \cellcolor[RGB]{255,255,210}0.992 & \cellcolor[RGB]{255,255,210}0.187 & \cellcolor[RGB]{255,255,210}0.265 & \cellcolor[RGB]{255,255,210}0.977 & \cellcolor[RGB]{255,255,210}0.171 \\
    \hspace{1em}\textbf{MirR3R} & \cellcolor[RGB]{76,149,115}0.021 & \cellcolor[RGB]{250,253,203}0.992 & \cellcolor[RGB]{86,167,124}0.099 & \cellcolor[RGB]{254,214,158}0.027 & \cellcolor[RGB]{255,254,209}0.989 & \cellcolor[RGB]{207,234,160}0.164 & \cellcolor[RGB]{206,234,159}0.232 & \cellcolor[RGB]{255,253,207}0.971 & \cellcolor[RGB]{255,250,202}0.174 \\
    \hspace{1em}FT-Tran & \cellcolor[RGB]{217,217,217}0.022 & \cellcolor[RGB]{217,217,217}0.991 & \cellcolor[RGB]{217,217,217}0.100 & \cellcolor[RGB]{217,217,217}0.027 & \cellcolor[RGB]{217,217,217}0.989 & \cellcolor[RGB]{217,217,217}0.178 & \cellcolor[RGB]{217,217,217}0.232 & \cellcolor[RGB]{217,217,217}0.970 & \cellcolor[RGB]{217,217,217}0.175 \\
    \hspace{1em}FT-Mirror & \cellcolor[RGB]{217,217,217}0.023 & \cellcolor[RGB]{217,217,217}0.989 & \cellcolor[RGB]{217,217,217}0.109 & \cellcolor[RGB]{217,217,217}0.029 & \cellcolor[RGB]{217,217,217}0.989 & \cellcolor[RGB]{217,217,217}0.160 & \cellcolor[RGB]{217,217,217}0.213 & \cellcolor[RGB]{217,217,217}0.948 & \cellcolor[RGB]{217,217,217}0.187 \\
    \midrule
    \multicolumn{1}{@{}l}{\makebox[0pt][l]{\emph{Pair (MASt3R)}}} & \multicolumn{9}{c}{$-8\%$\,{\color[RGB]{255,241,187}\rule{5pt}{5pt}}{\color[RGB]{255,250,203}\rule{5pt}{5pt}}{\color[RGB]{249,253,203}\rule{5pt}{5pt}}{\color[RGB]{238,248,187}\rule{5pt}{5pt}}{\color[RGB]{227,243,173}\rule{5pt}{5pt}}{\color[RGB]{212,237,163}\rule{5pt}{5pt}}{\color[RGB]{197,230,154}\rule{5pt}{5pt}}{\color[RGB]{180,223,149}\rule{5pt}{5pt}}{\color[RGB]{161,215,147}\rule{5pt}{5pt}}{\color[RGB]{141,206,144}\rule{5pt}{5pt}}{\color[RGB]{119,195,139}\rule{5pt}{5pt}}{\color[RGB]{97,184,133}\rule{5pt}{5pt}}{\color[RGB]{88,170,126}\rule{5pt}{5pt}}{\color[RGB]{80,156,119}\rule{5pt}{5pt}}\,$+74\%$} \\
    \hspace{1em}Pretrained & \cellcolor[RGB]{255,255,210}0.059 & \cellcolor[RGB]{255,255,210}0.949 & \cellcolor[RGB]{255,255,210}0.260 & \cellcolor[RGB]{255,255,210}0.055 & \cellcolor[RGB]{255,255,210}0.950 & \cellcolor[RGB]{255,255,210}0.351 & \cellcolor[RGB]{255,255,210}0.224 & \cellcolor[RGB]{255,255,210}0.953 & \cellcolor[RGB]{255,255,210}0.214 \\
    \hspace{1em}\textbf{MirR3R} & \cellcolor[RGB]{76,149,115}0.015 & \cellcolor[RGB]{247,252,199}0.991 & \cellcolor[RGB]{89,173,127}0.094 & \cellcolor[RGB]{151,210,146}0.031 & \cellcolor[RGB]{249,252,201}0.984 & \cellcolor[RGB]{157,213,147}0.205 & \cellcolor[RGB]{255,242,189}0.243 & \cellcolor[RGB]{255,253,208}0.942 & \cellcolor[RGB]{244,250,195}0.201 \\
    \hspace{1em}FT-Tran & \cellcolor[RGB]{217,217,217}0.016 & \cellcolor[RGB]{217,217,217}0.990 & \cellcolor[RGB]{217,217,217}0.095 & \cellcolor[RGB]{217,217,217}0.030 & \cellcolor[RGB]{217,217,217}0.986 & \cellcolor[RGB]{217,217,217}0.201 & \cellcolor[RGB]{217,217,217}0.249 & \cellcolor[RGB]{217,217,217}0.945 & \cellcolor[RGB]{217,217,217}0.198 \\
    \hspace{1em}FT-Mirror & \cellcolor[RGB]{217,217,217}0.016 & \cellcolor[RGB]{217,217,217}0.990 & \cellcolor[RGB]{217,217,217}0.102 & \cellcolor[RGB]{217,217,217}0.031 & \cellcolor[RGB]{217,217,217}0.984 & \cellcolor[RGB]{217,217,217}0.187 & \cellcolor[RGB]{217,217,217}0.236 & \cellcolor[RGB]{217,217,217}0.913 & \cellcolor[RGB]{217,217,217}0.239 \\
    \midrule
    \multicolumn{1}{@{}l}{\makebox[0pt][l]{\emph{Multi-view ($\pi^3$)}}} & \multicolumn{9}{c}{$-24\%$\,{\color[RGB]{249,166,130}\rule{5pt}{5pt}}{\color[RGB]{252,185,138}\rule{5pt}{5pt}}{\color[RGB]{254,203,148}\rule{5pt}{5pt}}{\color[RGB]{254,217,160}\rule{5pt}{5pt}}{\color[RGB]{254,232,173}\rule{5pt}{5pt}}{\color[RGB]{255,241,187}\rule{5pt}{5pt}}{\color[RGB]{255,250,203}\rule{5pt}{5pt}}{\color[RGB]{249,253,203}\rule{5pt}{5pt}}{\color[RGB]{238,248,187}\rule{5pt}{5pt}}{\color[RGB]{227,243,173}\rule{5pt}{5pt}}{\color[RGB]{212,237,163}\rule{5pt}{5pt}}{\color[RGB]{197,230,154}\rule{5pt}{5pt}}{\color[RGB]{180,223,149}\rule{5pt}{5pt}}{\color[RGB]{161,215,147}\rule{5pt}{5pt}}{\color[RGB]{141,206,144}\rule{5pt}{5pt}}{\color[RGB]{119,195,139}\rule{5pt}{5pt}}{\color[RGB]{97,184,133}\rule{5pt}{5pt}}{\color[RGB]{88,170,126}\rule{5pt}{5pt}}{\color[RGB]{80,156,119}\rule{5pt}{5pt}}\,$+44\%$} \\
    \hspace{1em}Pretrained & \cellcolor[RGB]{255,255,210}0.015 & \cellcolor[RGB]{255,255,210}0.992 & \cellcolor[RGB]{255,255,210}0.097 & \cellcolor[RGB]{255,255,210}0.017 & \cellcolor[RGB]{255,255,210}0.990 & \cellcolor[RGB]{255,255,210}0.123 & \cellcolor[RGB]{255,255,210}0.226 & \cellcolor[RGB]{255,255,210}0.986 & \cellcolor[RGB]{255,255,210}0.136 \\
    \hspace{1em}\textbf{MirR3R} & \cellcolor[RGB]{76,149,115}0.008 & \cellcolor[RGB]{254,255,209}0.996 & \cellcolor[RGB]{137,204,143}0.069 & \cellcolor[RGB]{254,198,144}0.020 & \cellcolor[RGB]{255,255,210}0.989 & \cellcolor[RGB]{249,162,128}0.154 & \cellcolor[RGB]{255,244,192}0.236 & \cellcolor[RGB]{255,254,208}0.980 & \cellcolor[RGB]{254,210,154}0.156 \\
    \hspace{1em}FT-Tran & \cellcolor[RGB]{217,217,217}0.008 & \cellcolor[RGB]{217,217,217}0.996 & \cellcolor[RGB]{217,217,217}0.071 & \cellcolor[RGB]{217,217,217}0.020 & \cellcolor[RGB]{217,217,217}0.988 & \cellcolor[RGB]{217,217,217}0.154 & \cellcolor[RGB]{217,217,217}0.239 & \cellcolor[RGB]{217,217,217}0.980 & \cellcolor[RGB]{217,217,217}0.160 \\
    \hspace{1em}FT-Mirror & \cellcolor[RGB]{217,217,217}0.009 & \cellcolor[RGB]{217,217,217}0.996 & \cellcolor[RGB]{217,217,217}0.072 & \cellcolor[RGB]{217,217,217}0.019 & \cellcolor[RGB]{217,217,217}0.988 & \cellcolor[RGB]{217,217,217}0.136 & \cellcolor[RGB]{217,217,217}0.242 & \cellcolor[RGB]{217,217,217}0.980 & \cellcolor[RGB]{217,217,217}0.161 \\
    \bottomrule
  \end{tabular}}
  \caption{\textbf{MirR3R preserves model capability for general reconstruction.} We evaluate depth on three benchmarks without mirrors. MirR3R remains close to Pretrained model performance while improving on mirror scenes.}
  \label{tab:bench}
\end{table}

\paragraph{Reflected points.} Tab.~\ref{tab:reflect} compares MirR3R (with MoGe-2) to Reflect3r on the reflected points (example in Fig.~\ref{fig:qual_reflect}) and the mirror plane. MirR3R reduces the Chamfer distance by 51--81\%, Rel$_p$ by 53--82\%, and the depth and angular errors of the mirror plane by 95--98\% and 79--91\%. Using only two feed-forward passes, MirR3R is also much faster; it takes 41.5--78\,ms, whereas Reflect3r's optimization takes 5.14\,s.

\paragraph{Non-mirror scenes.} Our mirror-aware fine-tuning still keeps general reconstruction quality on the benchmarks without mirrors (Tab.~\ref{tab:bench}): $\delta_1$ changes by $-$0.3\% to $+$4.4\% on synthetic scenes, and stays within 1.2\% of the pretrained models on the real 7Scenes.

\paragraph{Mask source.} Tab.~\ref{tab:mask_source} uses different mirror masks at test time: the ground truth, SAM 3~\cite{sam3_iclr2026} and DAM~\citep{dam_cvpr2025}. MirR3R stays accurate with predicted masks: on the real set, the Chamfer rises by at most 5.4\% over the true mask (all base models in App.~\ref{sec:supp_ablation}).
\paragraph{Computational overhead.} The second pass costs either time or memory (Tab.~\ref{tab:ablation}). Run sequentially, the two passes double the time at under 3\% more memory; on two GPUs, they add 4--33\% time at twice the memory; a batch of two on one GPU lies in between.

\begin{table}[t]
  \centering
  \scriptsize
  \setlength{\tabcolsep}{3pt}
  \resizebox{\columnwidth}{!}{%
  \begin{tabular}{@{}l r c ccc@{}}
    \toprule
    & & \multicolumn{4}{c}{Time (ms) / Peak memory (GB)} \\
    \cmidrule(l){3-6}
    Model & Params & Pretrained & Ours, seq. & Ours, batch 2 & Ours, 2 GPUs \\
    \midrule
        MoGe-2 & 331M & 39 / 2.31 & 78 / 2.32 & 67 / 3.33 & 41.5 / 4.64 \\
        MASt3R & 689M & 42 / 3.56 & 82 / 3.66 & 72 / 4.48 & 56 / 7.14 \\
        $\pi^3$ & 959M & 134 / 5.28 & 267 / 5.33 & 245 / 5.62 & 140 / 10.54 \\
    \bottomrule
  \end{tabular}%
  }
  \caption{\textbf{Inference time and peak memory.} Pretrained uses one pass, while MirR3R uses two, which could be run sequentially, as a batch of two, or in parallel on two GPUs. Running on two GPUs keeps the time close to the Pretrained model, while running sequentially keeps peak memory similar.}
  \label{tab:ablation}
\end{table}

\begin{table}[t]
  \centering
  \scriptsize
  \setlength{\tabcolsep}{4pt}
  \begin{tabular}{@{}l ccc ccc@{}}
    \toprule
    & \multicolumn{3}{c}{MirRooms-Syn} & \multicolumn{3}{c}{MirRooms-Real} \\
    \cmidrule(lr){2-4} \cmidrule(l){5-7}
    Mask source & Chamfer$\downarrow$ & Rel$_p$$\downarrow$ & NC$\uparrow$ & Chamfer$\downarrow$ & Rel$_p$$\downarrow$ & NC$\uparrow$ \\
    \midrule
    Ground truth & \textbf{0.059} & \textbf{0.026} & \textbf{0.963} & \textbf{0.204} & \textbf{0.304} & \textbf{0.831} \\
    SAM 3 & 0.093 & 0.043 & 0.944 & 0.215 & 0.333 & 0.808 \\
    DAM & \underline{0.069} & \underline{0.030} & \underline{0.959} & \underline{0.205} & \underline{0.305} & \underline{0.829} \\
    \bottomrule
  \end{tabular}
  \caption{\textbf{Effect of the mirror segmentation model.} We run MirR3R with MASt3R using the ground-truth mask, a SAM 3 mask, or a DAM mask at test time. We show the Combined points. Predicted masks give results close to the ground-truth mask.}
  \label{tab:mask_source}
\end{table}

\par\medskip\noindent More results, analysis, and ablations are in App.~\ref{sec:supp_eval}.

\vspace{-0.25cm}
\section{Conclusion}
\label{sec:conclusion}
\vspace{-0.25em}
We introduce MirR3R, a framework that makes feed-forward 3D models mirror-aware. It resolves the ambiguity at mirror pixels by recovering the transmitted, mirror, and reflected points from two passes with shared weights. Fine-tuned on synthetic data, MirR3R improves reconstruction in mirror regions and mostly preserves performance on scenes without mirrors. We also contribute the MirRooms-Syn dataset and the MirRooms-Real benchmark to support future research on mirror-aware reconstruction.
 Future work could extend MirR3R from planar mirrors to large, rough, and curved reflectors. We view MirR3R as a first step toward mirror understanding in feed-forward 3D models, a capability essential for their real-world deployment. We discuss limitations and future directions in App.~\ref{sec:supp_discussion}.

{
    \small
    \bibliographystyle{ieeenat_fullname}
    \bibliography{arxiv}
}

\appendix
\twocolumn[{%
  \begin{center}
    {\Large \bf Supplementary Material\par}
    \vspace{12pt}
  \end{center}
}]
\section{Additional Details}
\label{sec:supp_details}

\subsection{MirR3R}
\label{sec:supp_mirr3r}

This section gives the details of MirR3R that are omitted from Sec.~\ref{subsec:arch}. We describe how we estimate the mirror normal, how the normal loss and the confidence weighting are computed, and the settings we use for fine-tuning.

\paragraph{Normal estimation.}
At a mirror pixel $u$, the mirror plane passes through $P^i_{\text{mirr}}(u)$, so we only need to estimate its normal from the with-mirror pointmap.
At inference, $N^i_{\text{mirr}}$ is the eigenvector with the smallest eigenvalue of the covariance of the points in the mirror mask,
\begin{equation}
  \Sigma^i = \frac{1}{|\mathcal{M}^i|} \sum_{v \in \mathcal{M}^i} (p_v - \mu)(p_v - \mu)^{\top}, \quad
  \mu = \frac{1}{|\mathcal{M}^i|} \sum_{v \in \mathcal{M}^i} p_v,
\end{equation}
where $\mathcal{M}^i$ is the set of valid mirror pixels of view $i$ and $p_v = P^i_{\text{mirr}}(v)$. This gives one normal per view, shared by all its mirror pixels. This is the orthogonal least-squares plane fit to the mirror points, which can equivalently be computed with an SVD of the centered points (the normal is the right singular vector with the smallest singular value). During training, we use the cross product of finite differences instead,
\begin{equation}
  N^i_{\text{mirr}}(u) = \frac{a \times b}{\|a \times b\|},
\end{equation}
where $a = P^i_{\text{mirr}}(u + e_x) - P^i_{\text{mirr}}(u)$, $b = P^i_{\text{mirr}}(u + e_y) - P^i_{\text{mirr}}(u)$, and $e_x$, $e_y$ are unit pixel offsets.

\paragraph{Normal loss.}
Errors in the mirror normal propagate to the reflected points through Eq.~\ref{eq:reflect}, so the normal loss $\mathcal{L}_{\text{normal}}$ (Sec.~\ref{subsec:arch}) supervises the per-pixel normal $N^i_{\text{mirr}}(u)$, computed from $P^i_{\text{mirr}}$ with the cross product above. For each mirror pixel, the term is $1$ minus the absolute cosine similarity between the estimated normal and the ground-truth mirror normal $N^{i,\text{gt}}_{\text{mirr}}(u)$, so it is zero when they are parallel. The loss sums over the mirror pixels of all views.

\paragraph{Confidence weighting.}
For models that predict a confidence map $C^i_*$, we use different confidence regularization weights for mirror and non-mirror pixels, $\alpha_{\text{mirr}}=0.25$ and $\alpha_{\text{real}}=0.2$. This keeps the model from down-weighting the confidence on the mirror pixels to ignore them. Let $\ell^i_*(u)$ be the regression loss of the model for the pointmap $P^i_*$, with $* \in \{\text{tran}, \text{mirr}\}$. Then
\begin{equation}
  \begin{aligned}
    \mathcal{L}_{*} = \sum_{i,u} &\big(1 - M^i_{\text{mirr}}(u)\big)\Big[C^i_*(u)\,\ell^i_*(u) - \alpha_{\text{real}} \log C^i_*(u)\Big] \\
    &+ M^i_{\text{mirr}}(u)\Big[C^i_*(u)\,\ell^i_*(u) - \alpha_{\text{mirr}} \log C^i_*(u)\Big].
  \end{aligned}
\end{equation}

\paragraph{Implementation details.}
We fine-tune the pretrained model on our synthetic dataset with the AdamW optimizer for 30 epochs (the architecture analysis in App.~\ref{sec:supp_ablation} uses the epoch-20 checkpoint), with a lower learning rate for the encoder. The base learning rate is $10^{-4}$ for MASt3R and $10^{-5}$ for MoGe-2 and $\pi^3$, and the encoder learning rate is $10^{-5}$ for MASt3R and $10^{-6}$ for MoGe-2. The loss weights are $\lambda_t=1$, $\lambda_m=1$ and $\lambda_n=5$. The batch size varies with the image resolution, so we report the average: 60 for MASt3R, 32 for MoGe-2 and 72 for $\pi^3$. For the image resolution and the other training settings, we follow the original specification of each model. We train on NVIDIA H200 and RTX PRO 6000 Blackwell GPUs, and we use the ground-truth mirror masks for training and, by default, for evaluation. At inference, MirR3R needs two forward passes and no per-scene optimization.

\subsection{MirRooms-Syn}
\label{sec:supp_syn}

\begin{figure*}[t]
  \centering
  \includegraphics[width=\linewidth]{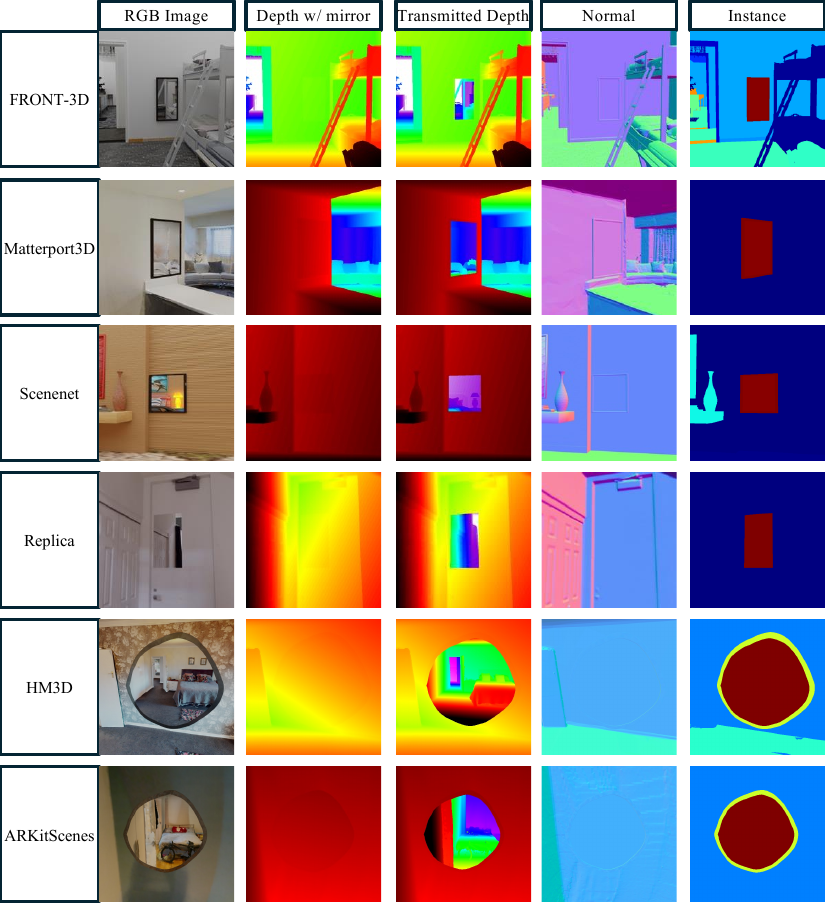}
  \caption{\textbf{Examples from MirRooms-Syn.} Each row is one source. The columns show the RGB image, the depth with the mirror (depth to the mirror surface), the transmitted depth, the normals and the segmentation map.}
  \label{fig:supp_syn_examples}
\end{figure*}

\paragraph{Mirror and object placement procedure.}
We place mirrors on near-vertical surfaces. A candidate anchor is a point on a face whose normal is within $5^\circ$ of horizontal. For scenes with CAD meshes, we sample points on a grid on each face. For scenes with scanned meshes, we sample mesh triangles weighted by area. The anchors are ordered to prefer walls, large faces and heights near $1.4$\,m, and a minimum spacing keeps the mirrors of one scene apart.
For each anchor, we pick a random mirror shape from the assets and randomly add a compatible frame. We sample the width and the aspect ratio of the mirror, and if the placement fails, we retry with a smaller mirror. Most mirrors are between $0.6$\,m and $1.8$\,m on a side.
The mirror is placed against the wall, with its height set from the local floor and the anchor height. We reject a placement if there is no free space in front of the mirror, if there is not enough space behind it, if the mirror or its frame collides with the scene, or if a camera at the mirror sees too little of the scene.
We also place Objaverse~\cite{deitke2023objaverse} objects in front of some of the mirrors, seen both directly and in the reflection. We sample objects from a filtered list in proportion to their aesthetic score. The object is placed along the mirror normal with a random orientation and checked for collisions.

\begin{figure*}[t]
  \centering
  \includegraphics[width=\linewidth]{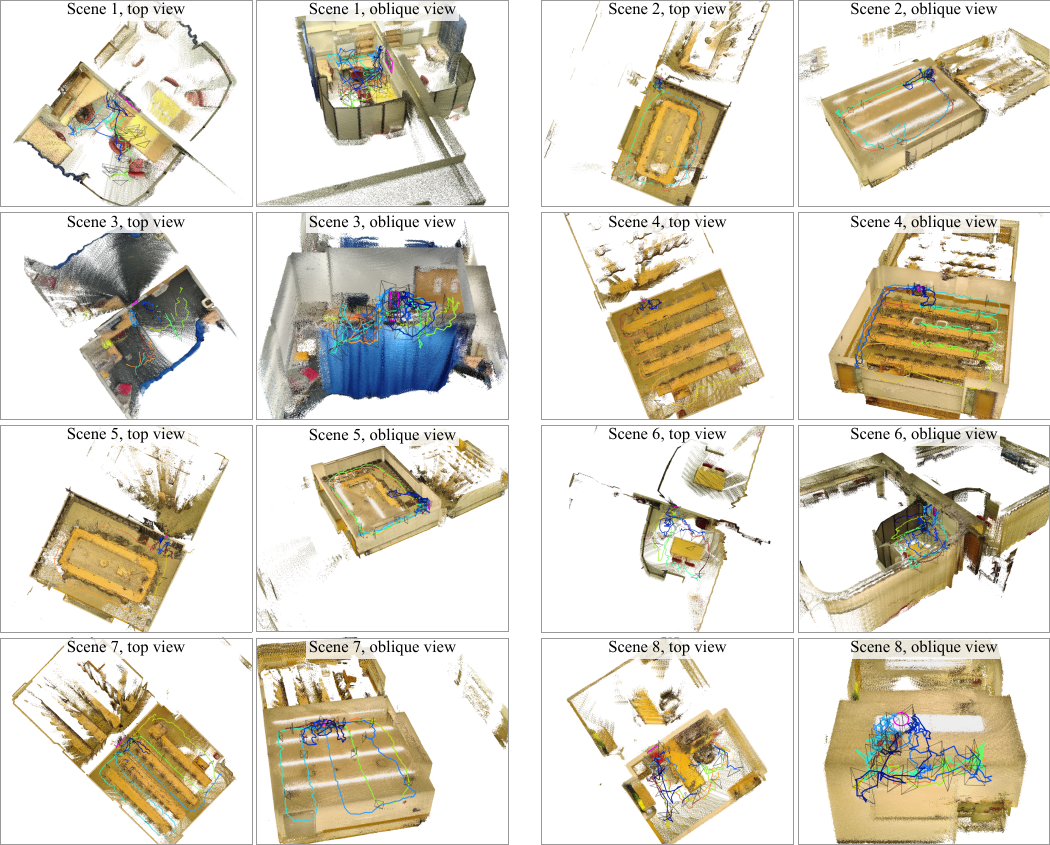}
  \caption{\textbf{Point clouds of the 8 MirRooms-Real scenes.} For each scene, we show the LiDAR points of the mirror scan from a top view and from an oblique view. The camera trajectory is colored from blue to red over time, and the mirror outline is magenta.}
  \label{fig:supp_real_pointclouds}
\end{figure*}

\begin{figure*}[t]
  \centering
  \includegraphics[width=\linewidth]{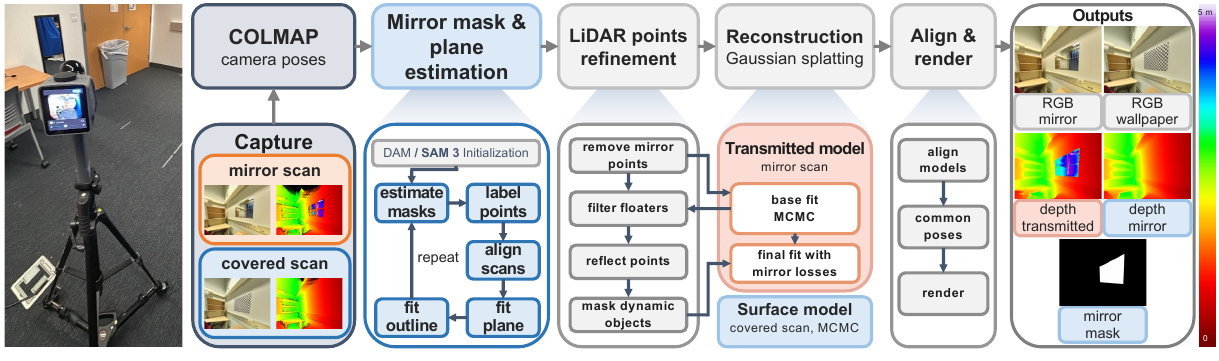}
  \caption{\textbf{MirRooms-Real capture setup and pre-processing pipeline.} Left: the RGB-LiDAR scanner is mounted on a tripod with a wheeled dolly. Right: we capture a mirror scan and a covered scan and estimate the camera poses with COLMAP. We then estimate the mirror mask and plane in a loop, refine the LiDAR points, reconstruct the transmitted model from the mirror scan and the surface model from the covered scan with Gaussian splatting, and align the models and render them at common poses. The outputs are the RGB images with the mirror and with the wallpaper, the transmitted and mirror depth (colors from 0 to 5\,m), and the mirror mask.}
  \label{fig:supp_real_pipeline}
\end{figure*}

\paragraph{Camera sampling and rendering.}
For each mirror, we render scans of up to 32 views each, with the camera placed around the mirror, within $\pm 60^\circ$ of the mirror normal and at $0.55$ to $1.75$\,m above the floor. The field of view is sampled between $45^\circ$ and $75^\circ$. We accept a camera if it is at least $0.35$\,m from the other cameras of the same mirror, if at least $18\%$ of the mirror is visible, and if no obstacle is closer than $0.3$\,m. A scan may have fewer views than requested if not enough cameras pass.
We render at $512\times512$ with 64 samples and 5 bounces. For every view we store the RGB image, the depth, the normals, a segmentation map, the camera pose and intrinsics, and the mirror plane. For the mirror pixels, we also store the depth along the reflected ray: we reflect the camera ray about the mirror normal, cast it from the mirror point, and take the median over three samples with a small random start offset.

\begin{table}[!t]
  \centering
  \scriptsize
  \setlength{\tabcolsep}{5pt}
  \resizebox{\columnwidth}{!}{%
  \begin{tabular}{@{}l cc ccc@{}}
    \toprule
    & \multicolumn{2}{c}{Rendering} & \multicolumn{3}{c}{LiDAR depth} \\
    \cmidrule(lr){2-3}\cmidrule(l){4-6}
    Model & PSNR$\uparrow$ & SSIM$\uparrow$ & Rel$_d$$\downarrow$ & RMSE (m)$\downarrow$ & $\delta_1$$\uparrow$ \\
    \midrule
    Surface & 28.63 & 0.923 & 0.0212 & 0.055 & 0.9951 \\
    Transmitted & 27.67 & 0.909 & 0.0491 & 0.183 & 0.9715 \\
    \bottomrule
  \end{tabular}}
  \caption{\textbf{Novel view rendering on held-out frames.} PSNR, SSIM and depth error of the renderings, measured against the held-out frames and LiDAR depth.}
  \label{tab:supp_heldout}
\end{table}

\paragraph{Dataset statistics.}
Table~\ref{tab:supp_syn_split} lists the size of each source and split. About $77\%$ of the mirrors have a frame. About $31\%$ of the scans have an object in front of the mirror. The data without mirrors consists of scans from the same sources that contain no mirror.

\begin{table*}[t]
  \centering
  \scriptsize
  \setlength{\tabcolsep}{5pt}
  \resizebox{\textwidth}{!}{%
  \begin{tabular}{@{}l cccc c cccc@{}}
    \toprule
    & \multicolumn{4}{c}{With mirrors (MirRooms-Syn)} & & \multicolumn{4}{c}{Without mirrors (MirRooms-Syn)} \\
    \cmidrule(lr){2-5}\cmidrule(l){7-10}
    Source & Train & Val & Test & Total & & Train & Val & Test & Total \\
    \midrule
    3D-FRONT & 233 / 5,590 / 146,614 & 29 / 709 / 19,565 & 29 / 728 / 18,865 & 291 / 7,027 / 185,044 & & 134 / 3,116 / 22,151 & 17 / 406 / 2,774 & 13 / 322 / 1,896 & 164 / 3,844 / 26,821 \\
    SceneNet & 48 / 1,672 / 27,122 & 6 / 243 / 3,722 & 6 / 230 / 5,272 & 60 / 2,145 / 36,116 & & 48 / 1,346 / 11,627 & 6 / 185 / 1,584 & 6 / 260 / 1,338 & 60 / 1,791 / 14,549 \\
    Replica & 12 / 1,506 / 30,305 & 3 / 185 / 3,640 & 3 / 216 / 3,620 & 18 / 1,907 / 37,565 & & 12 / 562 / 4,749 & 3 / 140 / 1,339 & 3 / 100 / 795 & 18 / 802 / 6,883 \\
    Matterport3D & 59 / 2,592 / 71,454 & 8 / 278 / 8,024 & 8 / 286 / 8,622 & 75 / 3,156 / 88,100 & & 59 / 1,503 / 10,491 & 8 / 237 / 1,816 & 8 / 220 / 1,504 & 75 / 1,960 / 13,811 \\
    HM3D & 301 / 4,564 / 59,552 & 37 / 570 / 7,481 & 38 / 576 / 7,512 & 376 / 5,710 / 74,545 & & 137 / 2,612 / 13,644 & 13 / 242 / 1,320 & 24 / 469 / 2,628 & 174 / 3,323 / 17,592 \\
    ARKitScenes & 1,044 / 4,141 / 23,010 & 122 / 497 / 2,735 & 122 / 512 / 2,854 & 1,288 / 5,150 / 28,599 & & 61 / 1,066 / 1,352 & 1 / 20 / 20 & 7 / 140 / 201 & 69 / 1,226 / 1,573 \\
    \midrule
    Total & 1,697 / 20,065 / 358,057 & 205 / 2,482 / 45,167 & 206 / 2,548 / 46,745 & 2,108 / 25,095 / 449,969 & & 451 / 10,205 / 64,014 & 48 / 1,230 / 8,853 & 61 / 1,511 / 8,362 & 560 / 12,946 / 81,229 \\
    \bottomrule
  \end{tabular}}
  \caption{\textbf{MirRooms-Syn statistics.} Scenes / scans / images per source and split, for the data with mirrors and the data without mirrors.}
  \label{tab:supp_syn_split}
\end{table*}

\paragraph{Example images from the dataset.}
Figure~\ref{fig:supp_syn_examples} shows examples from each of the six sources.

\subsection{MirRooms-Real}
\label{sec:supp_real}

\paragraph{Scan procedure.}
We capture each scene with a 3DMakerpro Raven scanner, which records RGB and LiDAR. We mount the scanner on a tripod with a wheeled dolly (Fig.~\ref{fig:supp_real_pipeline}, left) and move it through the room (Fig.~\ref{fig:supp_real_pointclouds} shows the LiDAR points and camera trajectory of each scene). A LiDAR beam that hits a mirror takes a three-bounce path, so a direct scan measures the transmitted depth and not the mirror surface. We therefore take two scans of each scene, one after the other on the same day. In the \emph{mirror} scan, the mirror is in place, and its images and LiDAR points give the transmitted view. For the \emph{covered} scan, we cover the mirror with a thin checkerboard wallpaper and change nothing else, so the LiDAR measures the mirror surface. Together, they give two points for every pixel in the mirror region.

\paragraph{Pre-processing pipeline.}
Figure~\ref{fig:supp_real_pipeline} shows the pipeline. We estimate the camera poses of each scan with COLMAP~\citep{schoenberger_sfm_cvpr2016} and align the two scans with FPFH features~\cite{rusu2009fast} and RANSAC~\cite{fischler1981random}. We estimate the mirror mask and plane with an automatic loop. The mirror mask is initialized with Detect Any Mirrors (DAM)~\citep{dam_cvpr2025} or SAM 3~\cite{sam3_iclr2026}, and each round labels the LiDAR points (real, mirror, transmitted, and glass noise), aligns the two scans on the non-mirror points, fits the mirror plane to the checkerboard points of the covered scan, finds the mirror outline from the LiDAR points, and recomputes the masks. The loop stops when the outline IoU reaches $0.98$ and the alignment and plane change by less than 1\,mm and $0.05^\circ$, or after 5 rounds. The final mask of a frame is the region where the camera ray hits the plane inside the outline, with the camera on the room side and the plane not occluded by the scene.
We reconstruct each scan with Gaussian splatting (MCMC densification~\cite{kheradmand2024mcmc}, 3M Gaussians, 15k steps) at $384\times512$, initialized from the LiDAR points. We remove the LiDAR points on the mirror surface and the glass noise. For the target depth, we use the median of the LiDAR points of a pixel instead of the nearest point, because the nearest point lies about 7\,mm in front of the surface on average. After a first fit, we remove the LiDAR points that the model sees through in at least 3 views. In the final fit, we add the real points that are at least 1\,cm in front of the plane, reflected through the plane, as extra depth targets inside the mirror masks. Training also uses a depth loss, a normal loss with weight $0.05$, camera pose refinement, a per-image exposure, and a bilateral grid~\cite{wang2024bilateral}. The covered scan is reconstructed with the same procedure, without the extra reflected points.
We render every pose again with a fixed pinhole camera with a $65^\circ\times65^\circ$ field of view at $512\times512$. For the frames with the mirror, we turn the camera until the whole mirror is in view, and we drop the poses that show less than $90\%$ of the mirror. For the frames without the mirror, we turn the camera away until no part of the mirror outline is in view. For each frame we store the RGB image, the transmitted depth (the depth of the room behind the mirror), the surface depth (the depth of the mirror surface), the mirror mask, the mirror plane, and two validity masks. Depths are z-depth, stored as 16-bit PNG in millimeters. The benchmark has 8 scenes and 15,824 frames with mirrors in total.

\begin{figure*}[t]
  \centering
  \includegraphics[width=0.95\linewidth]{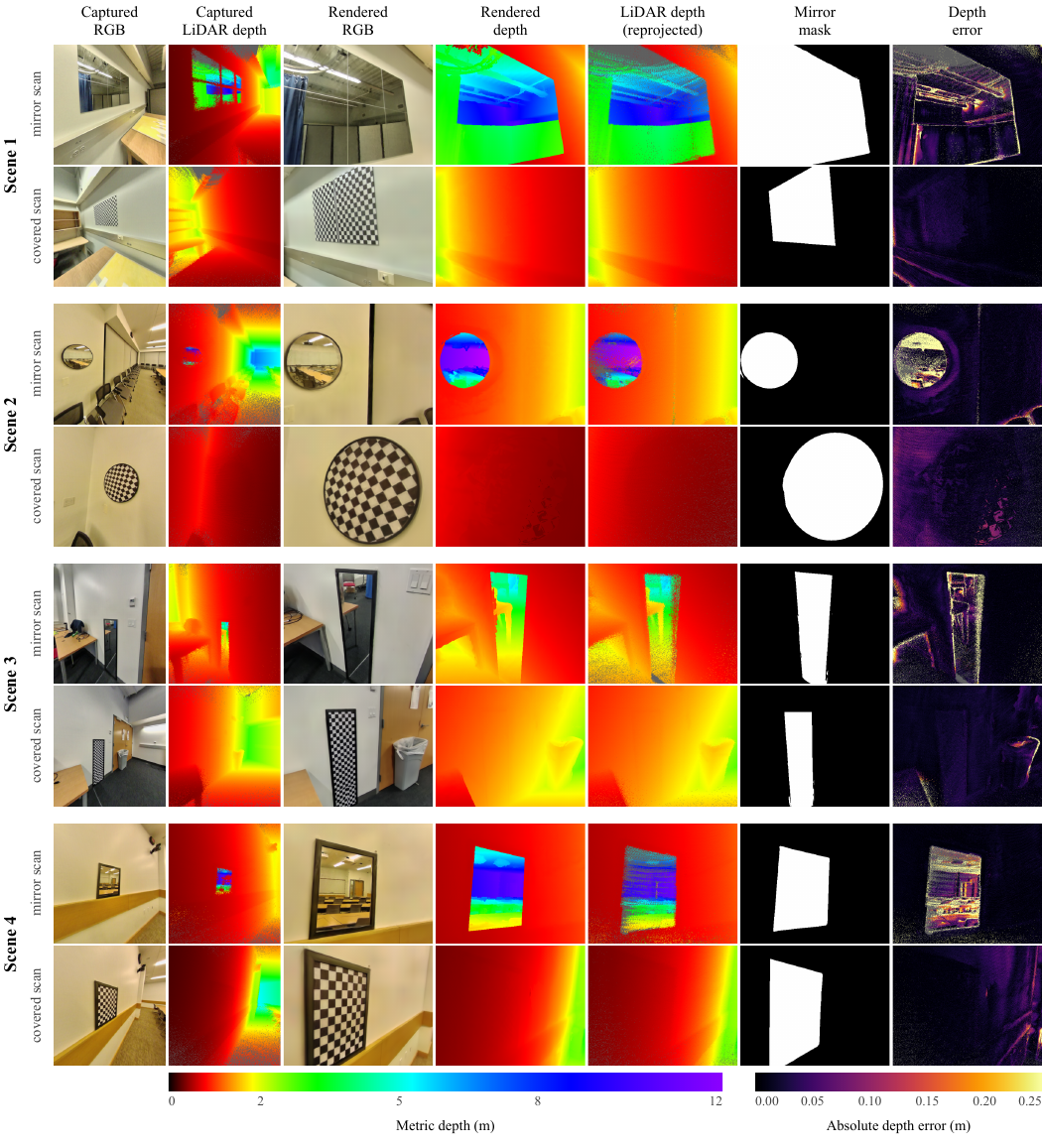}
  \caption{\textbf{Examples from MirRooms-Real (scenes 1--4).} For each scene, we show one frame from the mirror scan and one from the covered scan. The columns show the captured RGB image, the captured LiDAR depth, the rendered RGB image, the rendered depth, the LiDAR depth reprojected to the rendered pose, the mirror mask, and the absolute error between the rendered depth and the LiDAR depth. Gray marks pixels without LiDAR depth. The captured images of the covered scan show the checkerboard wallpaper on the mirror.}
  \label{fig:supp_real_examples_1}
\end{figure*}

\begin{figure*}[t]
  \centering
  \includegraphics[width=0.95\linewidth]{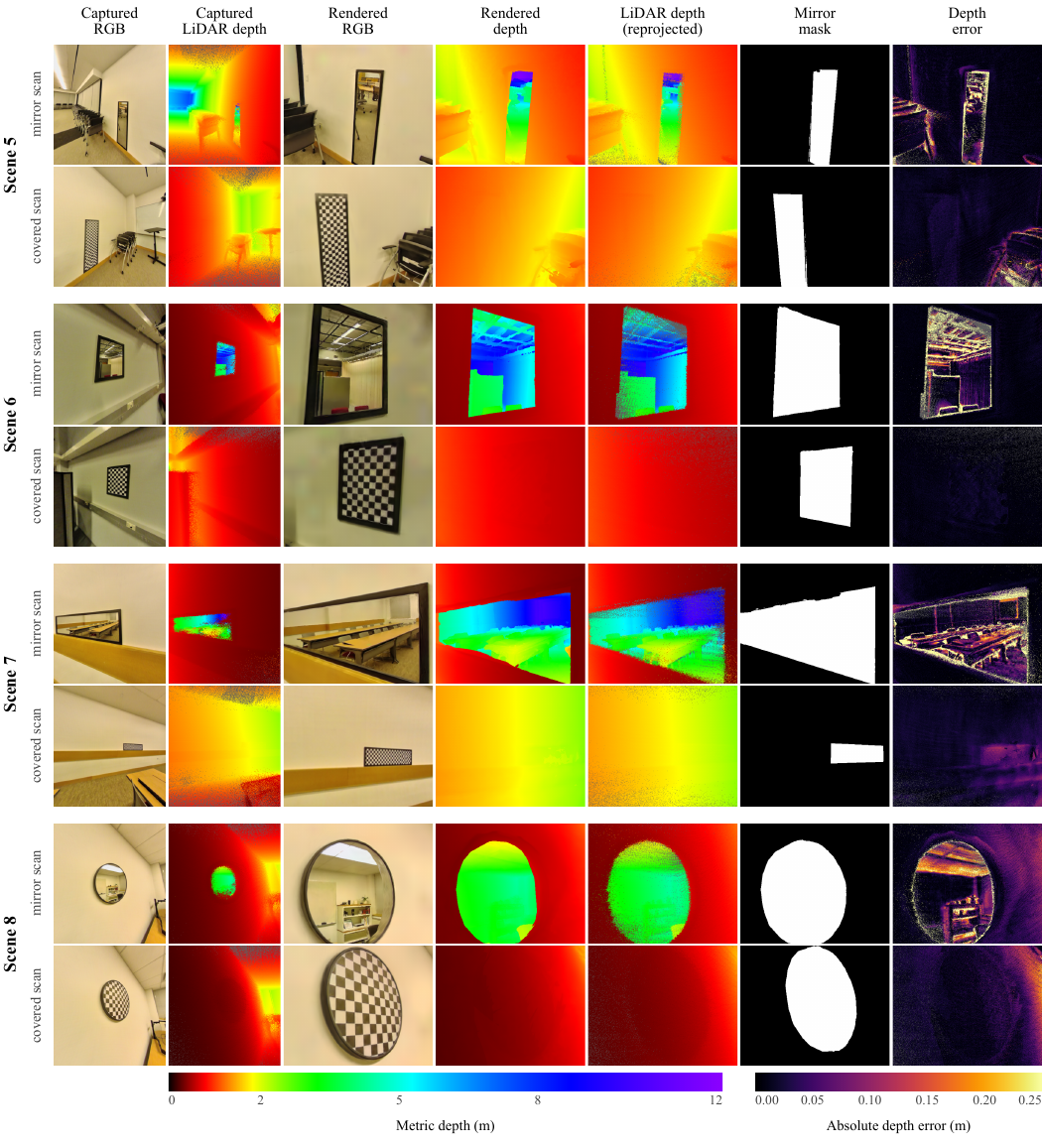}
  \caption{\textbf{Examples from MirRooms-Real (scenes 5--8).} Same layout as Fig.~\ref{fig:supp_real_examples_1}.}
  \label{fig:supp_real_examples_2}
\end{figure*}

\paragraph{Example images from the dataset.}
Figures~\ref{fig:supp_real_examples_1} and~\ref{fig:supp_real_examples_2} show one frame of each scene, from the mirror scan and from the covered scan.

\section{Additional Evaluation}
\label{sec:supp_eval}

\subsection{Evaluation protocol}
\label{sec:supp_protocol}

\begin{figure*}[t]
  \centering
  \includegraphics[width=\linewidth]{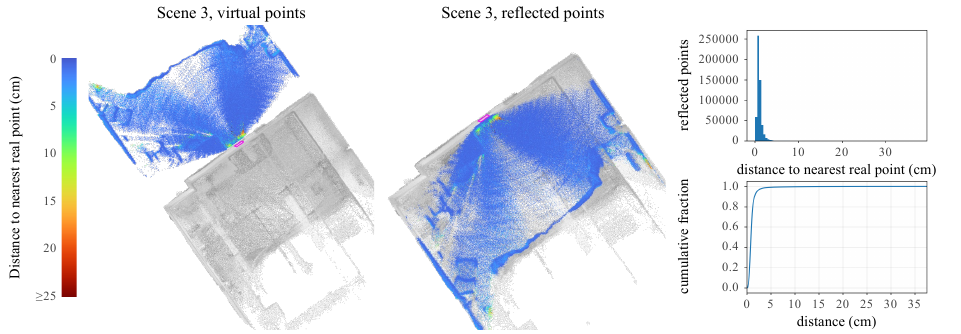}
  \caption{\textbf{Consistency of reflected points from MirRooms-Real ground truth (Scene 3).} Top view of the LiDAR points seen through the mirror (virtual points, behind the mirror plane, left) and after mirroring them across the fitted plane (right), colored by the distance to the nearest point of the covered scan (blue is 0, red is 25\,cm or more). Gray: covered-scan reference. Magenta: mirror outline. Most distances above 5\,cm come from missing real points not observed in the covered scan. Bottom: histogram and cumulative distribution of the distances.}
  \label{fig:supp_reflected}
\end{figure*}

\begin{figure*}[t]
  \centering
  \includegraphics[width=\linewidth]{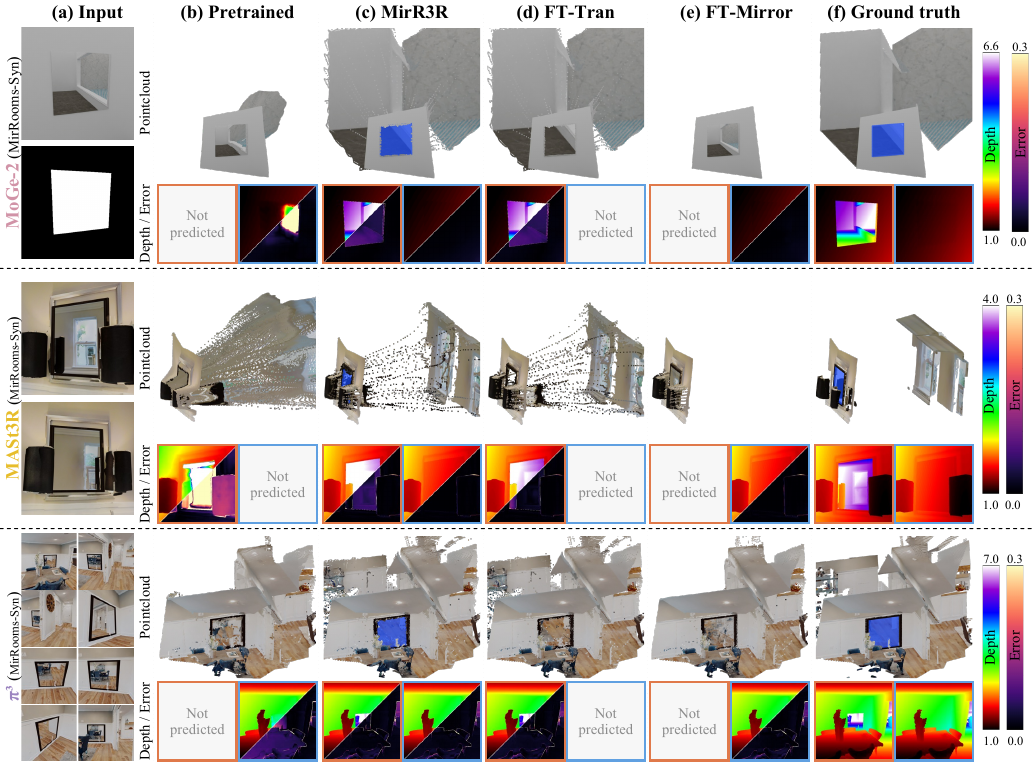}
  \caption{\textbf{Additional qualitative results on MirRooms-Syn.} Each row shows one base model on one scene: (a) input (with the mirror mask for MoGe-2), (b) Pretrained, (c) MirR3R, (d) FT-Tran, (e) FT-Mirror, (f) ground truth. FT-Tran and FT-Mirror are single-target models fine-tuned for the transmitted and the mirror points. We show the point cloud and the depth and error maps of the transmitted (left, orange) and mirror (right, blue) points. Each depth and error cell is split along the diagonal, with the depth in the upper left and the error in the lower right. Depth is in meters and the error is the relative error. Not predicted: the model has no output for this target.}
  \label{fig:supp_qual_syn}
\end{figure*}

\begin{figure*}[t]
  \centering
  \includegraphics[width=\linewidth]{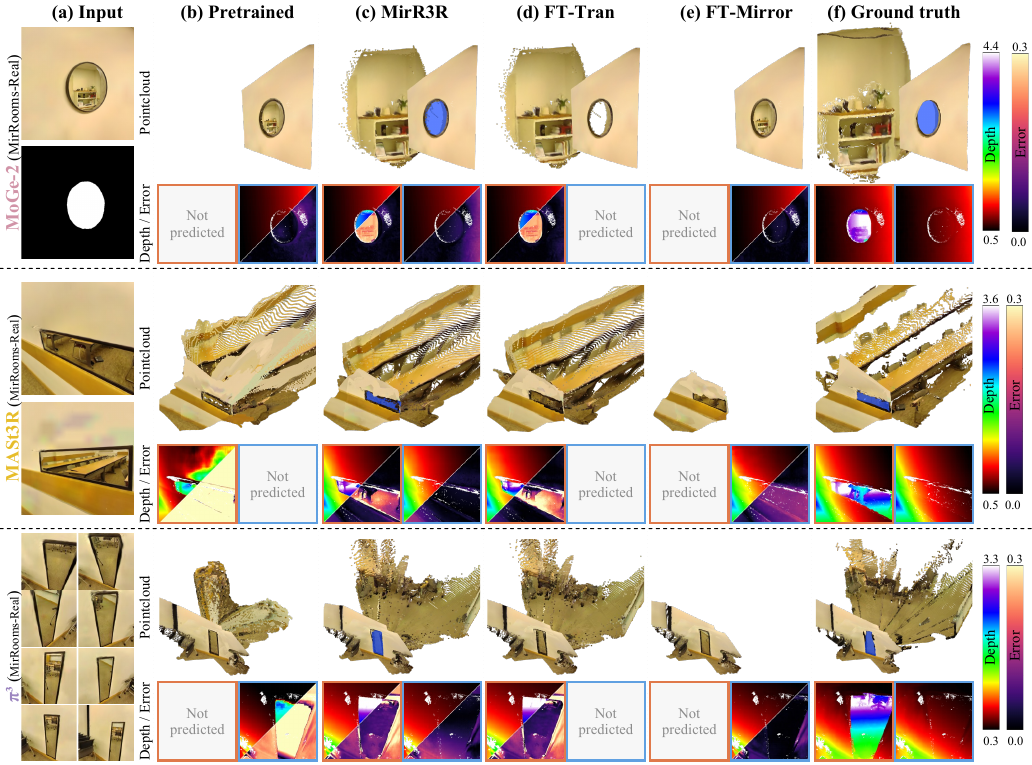}
  \caption{\textbf{Additional qualitative results on MirRooms-Real.} Same layout as Fig.~\ref{fig:supp_qual_syn}. For $\pi^3$, the input views are shown as a grid.}
  \label{fig:supp_qual_real}
\end{figure*}

\begin{figure*}[t]
  \centering
  \includegraphics[width=\linewidth]{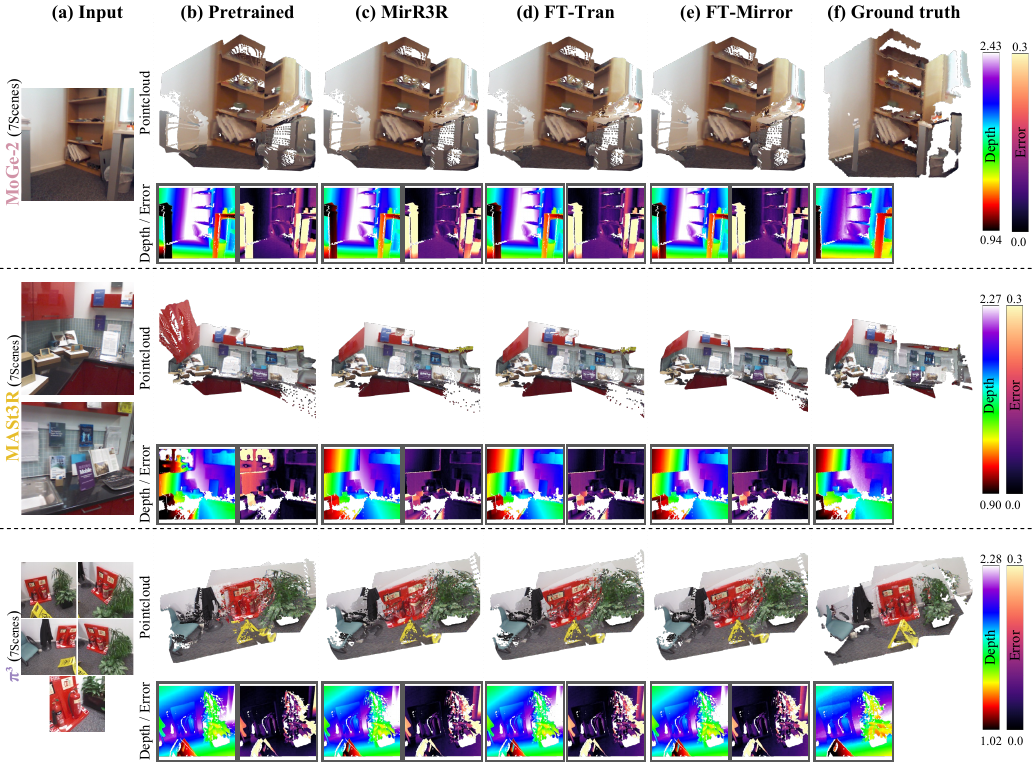}
  \caption{\textbf{Additional qualitative results on 7Scenes (no mirrors).} Same columns as Fig.~\ref{fig:supp_qual_syn}. Without a mirror there is a single set of points, so the depth (left) and the error (right) are shown in separate cells. The ground truth shows only the depth. For FT-Mirror, the depth and error are those of FT-Tran. In the MASt3R row, the pretrained model predicts transmitted points although the scene has no mirror, and MirR3R corrects them.}
  \label{fig:supp_qual_7scenes}
\end{figure*}

\paragraph{Alignment.}
Geometry predicted by a feed-forward model lies in an arbitrary scale and frame. So we need to align each prediction with the ground-truth geometry before evaluating the metrics. We align the transmitted and mirror pointmaps separately with their corresponding ground truths.

For the point-cloud metrics (accuracy, completion, normal consistency, Chamfer and Rel$_p$), we fit a single similarity transform (scale, rotation, translation) with the Umeyama algorithm~\citep{umeyama_pami1991}. This alignment is performed jointly on the outputs of all views predicted by the model in a single pass: a single frame for MoGe-2, an image pair for MASt3R, a multi-view group for $\pi^3$. We then refine the fit with point-to-point ICP~\citep{besl_pami1992}, initialized with the Umeyama estimate, to remove any residual misregistration. 
Chamfer is the sum of accuracy and completion. The relative per-pixel point error (Rel$_p$) is computed after the same alignment.

For the depth metrics (Rel$_d$, $\delta_1$, RMSE), we align each frame with a single scale factor, the median ratio of ground-truth to predicted depth over valid ground-truth pixels.

\paragraph{Combined metrics.}
A scene with a mirror can be interpreted through real points (for non-mirror pixels) and mirror and transmitted points (for mirror pixels) (Fig.~\ref{fig:geometry}). The combined pointmap metrics take a weighted average of the individual pointmap metrics of the real, transmitted, and mirror pointmap. The weights are proportional to the number of points of each type. The with-reflected pointmap is created using real points from non-mirror pixels and the reflected points from mirror pixels. The with-reflected pointmap is used for the metrics in Tab.~\ref{tab:reflect} and for Fig.~\ref{fig:qual_reflect}.

\subsection{Real-world benchmark validation}
\label{sec:supp_validation}

\paragraph{Novel view rendering evaluation on held-out test set.}
We evaluate the Gaussian splatting-based ground truth (App.~\ref{sec:supp_real}) of our real-world benchmark by rendering held-out frames. Table~\ref{tab:supp_heldout} reports the image quality (PSNR, SSIM) and the depth error against the held-out LiDAR depth, for the surface model reconstructed from the covered scan and the transmitted model reconstructed from the mirror scan. Both models render the held-out frames with a PSNR above 27\,dB and an SSIM above 0.9. The depth error is small: Rel$_d$ is 0.021 for the surface model and 0.049 for the transmitted model, and $\delta_1$ is above 0.97 for both. The surface model has the lower depth error, with an RMSE of 0.055\,m compared with 0.183\,m.

\paragraph{Evaluation of reflected pointmap.}
We evaluate the accuracy of the reflected points computed from the ground-truth transmitted and mirror points (Eq.~\ref{eq:reflect}) in our benchmark. As a reference, we use the covered scan of the same room. For this, we align the covered and the mirror scans of the same scene. For every reflected point, we measure the distance to the nearest reference point.
Table~\ref{tab:supp_reflect_consistency} reports the reflection point consistency for all 8 scenes, and Fig.~\ref{fig:supp_reflected} shows qualitative comparison for one scene. The reflected points cover the room in a fan region and lie accurately on the reference surfaces. The median distance is $12.7$\,mm across scenes, and, on average, $88.0\%$ of the points are within $5$\,cm, $94.8\%$ within $10$\,cm, and $98.8\%$ within $25$\,cm. The reference has a $1.5$\,cm resolution, so distances below about $1$\,cm are at its resolution limit. Most of the distances above $5$\,cm come from missing real points: the reflected points land at places the covered scan did not observe. 
\begin{table}[!t]
  \centering
  \small
  \setlength{\tabcolsep}{4pt}
  \resizebox{\columnwidth}{!}{%
  \begin{tabular}{@{}l r ccc ccc@{}}
    \toprule
    Scene & Points & Median (mm) & P90 (mm) & $\leq$5\,cm & $\leq$10\,cm & $\leq$25\,cm \\
    \midrule
    1 & 1,268,143 & 10.5 & 72.8 & 88.0 & 91.0 & 93.6 \\
    2 & 657,852 & 19.9 & 128.6 & 70.4 & 85.0 & 98.1 \\
    3 & 542,016 & 8.7 & 16.1 & 99.2 & 99.7 & 100.0 \\
    4 & 467,483 & 12.9 & 75.2 & 82.2 & 95.3 & 100.0 \\
    5 & 703,154 & 10.2 & 23.1 & 98.5 & 99.8 & 100.0 \\
    6 & 937,342 & 9.9 & 47.0 & 90.8 & 98.0 & 99.6 \\
    7 & 1,208,747 & 21.2 & 102.2 & 75.5 & 89.6 & 99.3 \\
    8 & 740,892 & 8.5 & 13.7 & 99.8 & 99.9 & 99.9 \\
    \midrule
    Mean & 815,704 & 12.7 & 59.8 & 88.0 & 94.8 & 98.8 \\
    \bottomrule
  \end{tabular}}
  \caption{\textbf{Reflection consistency per scene.} Distance from each reflected point to the nearest point of the covered scan: median and 90th percentile in mm, and the percentage of points within 5, 10 and 25\,cm. The last row is the mean over the 8 scenes.}
  \label{tab:supp_reflect_consistency}
\end{table}

\subsection{Qualitative results}
Figures~\ref{fig:supp_qual_syn}, \ref{fig:supp_qual_real} and~\ref{fig:supp_qual_7scenes} show more qualitative results for three base models, MoGe-2, MASt3R and $\pi^3$, on MirRooms-Syn, MirRooms-Real and 7Scenes. The layout follows Fig.~\ref{fig:qual1}. On the two mirror datasets, we show the transmitted and mirror outputs of each model, and on 7Scenes, which has no mirrors, MirR3R gives results comparable to the pretrained model.

\subsection{Additional analysis}
\label{sec:supp_ablation}

\paragraph{Architecture ablation.}
In Tab.~\ref{tab:supp_arch}, we analyze our design choice to perform two-pass inference (Sec.~\ref{subsec:arch}) to enable mirror-aware reconstruction. We evaluate our two-pass inference with different model-agnostic architectures that inject mirror conditioning at different stages: 1) an additional mirror mask channel at input (\emph{4-channel}), 2) a mixture-of-experts layer before the decoder (\emph{MoE}), and 3) separate heads after the decoder (\emph{two-head}). Additionally, for our two-pass approach, we analyze 4) low-rank (LoRA) fine-tuning instead of full fine-tuning. Here are additional details of these variants:

1) \emph{4-channel (RGBM).} The mask enters as a fourth input channel, and the patch embedding has 4 channels. Pass 1 sets that channel to $+1$ inside the mirror mask, and pass 2 sets it to $-1$ there. It is $0$ outside the mask in both passes. The RGB image is the same in both passes, and nothing is blacked out.

2) \emph{MoE (pre-decoder).} The encoder runs once and the decoder runs twice, once for each layer. Before the first decoder block, the encoder features are conditioned by a mixture-of-experts layer and added back as a residual. The layer has a LayerNorm, a router (a linear layer over the features and mask tokens) and two experts, each a feed-forward network. The mask tokens come from a patch embedding of the mask. For the transmitted layer the mask is all ones. For the mirror layer, it is $1$ everywhere except $0$ inside the mirror. The image is never blacked out, and the model returns all four outputs in a single call.

3) \emph{Two-head.} This is a single forward pass with no mask input. It has two separate DPT output heads that share a single encoder and decoder. One head predicts the transmitted pointmap and its confidence, and the other predicts the mirror-layer pointmap and its confidence. It tests whether two heads on one pass can replace the explicit second pass.

4) \emph{LoRA (rank 16).} Like MirR3R, it uses two passes. The encoder, the decoder, the embeddings and all LayerNorms are frozen. The adapters (rank 16, scaling 32) sit only on the attention layers: the encoder qkv and output projections, and the self- and cross-attention projections of both decoder branches. The MLP layers have no adapters. The DPT heads are fully trained.

We evaluate all variants on MirRooms-Syn (Tab.~\ref{tab:supp_arch}) with MASt3R as the base model. All methods start from the pretrained MASt3R ViT-Large 512 checkpoint, and we evaluate them after 20 epochs. All variants are fine-tuned on MirRooms-Syn with the same loss as our two-pass approach. We observe that our two-pass approach (MirR3R) performs best in Rel$_p$ and normal consistency (NC), computed on the combined pointmap, while requiring the fewest additional parameters. Only 4-channel, which feeds the mirror mask as a fourth input channel instead of MirR3R's masked/unmasked 3-channel inputs, matches it in Chamfer distance.

\begin{table}[!t]
  \centering
  \scriptsize
  \setlength{\tabcolsep}{4pt}
  \resizebox{\columnwidth}{!}{%
  \begin{tabular}{@{}l c ccc@{}}
    \toprule
    Variant & Param & Chamfer$\downarrow$ & Rel$_p$$\downarrow$ & NC$\uparrow$ \\
    \midrule
    MirR3R & 695.3M & \underline{0.0609} & \textbf{0.0273} & \textbf{0.9604} \\
    MASt3R-4-channel & 695.5M & \textbf{0.0605} & \underline{0.0275} & \underline{0.9589} \\
    MASt3R-MoE & 704.9M & 0.0615 & 0.0286 & 0.9580 \\
    MASt3R-Two-head & 742.3M & 0.0663 & 0.0309 & 0.9532 \\
    MASt3R-LoRA & 701.8M & 0.0642 & 0.0292 & 0.9546 \\
    \bottomrule
  \end{tabular}}
  \caption{\textbf{Architecture ablation.} Alternative ways to make MASt3R mirror-aware, on MirRooms-Syn (metrics on combined pointmap). MirR3R is our two-pass inference with MASt3R as the base. Param is the total number of parameters. All parameters are trained except for LoRA, which trains about 171M parameters.}
  \label{tab:supp_arch}
\end{table}

\paragraph{Effect of normals for reflected pointmap computation.}
We derive the reflected pointmap from the transmitted pointmap, the mirror pointmap and the mirror normal (Eq.~\ref{eq:reflect}), which is estimated from the mirror pointmap (App.~\ref{sec:supp_mirr3r}). By default, MirR3R uses the estimated mirror normal (Sec.~\ref{sec:supp_mirr3r}). To see how much the normal estimate limits the reflected points, Tab.~\ref{tab:supp_reflect_gtnormal} replaces it with the ground-truth mirror normal and keeps everything else the same. The ground-truth normal improves all three metrics on all three datasets, but the changes are small. On MirRooms-Syn, Chamfer drops from $0.304$ to $0.284$ ($6.6\%$), Rel$_p$ from $0.145$ to $0.137$, and NC rises from $0.810$ to $0.817$. On MirRooms-Real, the changes are smaller still: Chamfer drops by $0.013$ ($0.8\%$), Rel$_p$ by $0.007$, and NC rises by $0.002$. On the synthetic dataset of Reflect3r, the changes are the largest, with Chamfer dropping by $0.047$ ($10.4\%$) and NC rising by $0.016$. The estimated normal is therefore close to the ground-truth normal, and the error of the reflected points does not come mainly from the normal estimate.
\begin{table}[!t]
  \centering
  \scriptsize
  \setlength{\tabcolsep}{3pt}
  \resizebox{0.47\textwidth}{!}{%
  \begin{tabular}{@{}l ccc ccc ccc@{}}
    \toprule
    & \multicolumn{3}{c}{Chamfer$\downarrow$} & \multicolumn{3}{c}{Rel$_p$$\downarrow$} & \multicolumn{3}{c}{NC$\uparrow$} \\
    \cmidrule(lr){2-4} \cmidrule(lr){5-7} \cmidrule(l){8-10}
    Dataset & Est. & GT & $\Delta$ & Est. & GT & $\Delta$ & Est. & GT & $\Delta$ \\
    \midrule
    MirRooms-Syn & 0.304 & 0.284 & -0.020 & 0.145 & 0.137 & -0.008 & 0.810 & 0.817 & +0.007 \\
    MirRooms-Real & 1.561 & 1.548 & -0.013 & 0.462 & 0.455 & -0.007 & 0.585 & 0.587 & +0.002 \\
    Reflect3r (Syn.) & 0.452 & 0.405 & -0.047 & 0.184 & 0.171 & -0.013 & 0.707 & 0.723 & +0.016 \\
    \bottomrule
  \end{tabular}}
  \caption{\textbf{Reflected pointmap of MirR3R (MoGe-2 base) with the ground-truth mirror normal.} Est.\ uses the estimated mirror normal, as in Tab.~\ref{tab:reflect}. GT uses the ground-truth mirror normal. $\Delta$ is GT minus Est.}
  \label{tab:supp_reflect_gtnormal}
\end{table}

\begin{figure}[t]
    \centering
    \includegraphics[width=\columnwidth]{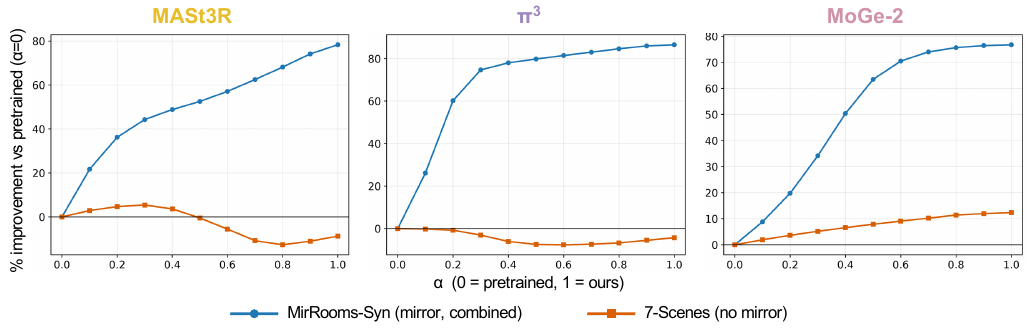}
    \caption{\textbf{Weight interpolation between the pretrained model and MirR3R.} Relative improvement $\Delta(\alpha)$ of Rel$_d$ over the pretrained model ($\alpha=0$) for
  MASt3R, $\pi^3$ and MoGe-2, on MirRooms-Syn (mirror, combined; in-distribution) and on 7Scenes (no mirror; out of distribution). Higher is better.}
    \label{fig:supp_interp}
  \end{figure}

\paragraph{Weight interpolation.}
  \label{sec:supp_interp}
  For each $\alpha \in [0,1]$, we interpolate the weights linearly between the pretrained model $\theta_{\text{pre}}$ and MirR3R $\theta_{\text{MirR3R}}$ \citep{wortsman2022robust},
  \begin{equation}
    \theta_\alpha = (1-\alpha)\,\theta_{\text{pre}} + \alpha\,\theta_{\text{MirR3R}},
  \end{equation} 
  and report the relative improvement of Rel$_d$ over the pretrained model,
  \begin{equation} 
    \Delta(\alpha) = 100 \cdot \frac{\text{Rel}_d(\theta_{\text{pre}}) - \text{Rel}_d(\theta_\alpha)}{\text{Rel}_d(\theta_{\text{pre}})}\,\%,
  \end{equation}
  so $\Delta(0)=0$, and a positive $\Delta$ means a lower error than the pretrained model. Figure~\ref{fig:supp_interp} shows $\Delta(\alpha)$ on MirRooms-Syn (mirror), which is
  in-distribution for the fine-tuning, and on 7Scenes (no mirror), which is out of distribution. On mirror scenes, the error drops steadily as $\alpha$ grows. At $\alpha=1$ the
  improvement reaches about $78\%$ for MASt3R, $87\%$ for $\pi^3$ and $77\%$ for MoGe-2. The cost appears on the scenes without mirrors. For MASt3R and $\pi^3$, the improvement on
  7Scenes becomes negative at larger $\alpha$ and reaches about $-9\%$ and $-4\%$ at $\alpha=1$, so specializing on mirrors costs some general accuracy. MoGe-2 shows no such cost,
  and its 7Scenes error even improves over the whole range. A small $\alpha$ balances the two. At $\alpha=0.2$ to $0.3$, the mirror error already drops by about $36$--$44\%$ for
  MASt3R, $60$--$75\%$ for $\pi^3$ and $20$--$34\%$ for MoGe-2, while the error on 7Scenes stays within about $3\%$ of the pretrained model, and for MASt3R and MoGe-2 it is slightly
  better. Weight interpolation therefore gives a simple way to trade off mirror understanding against generalization, without retraining.
  
\begin{figure}[t]
  \centering
  \includegraphics[width=\columnwidth]{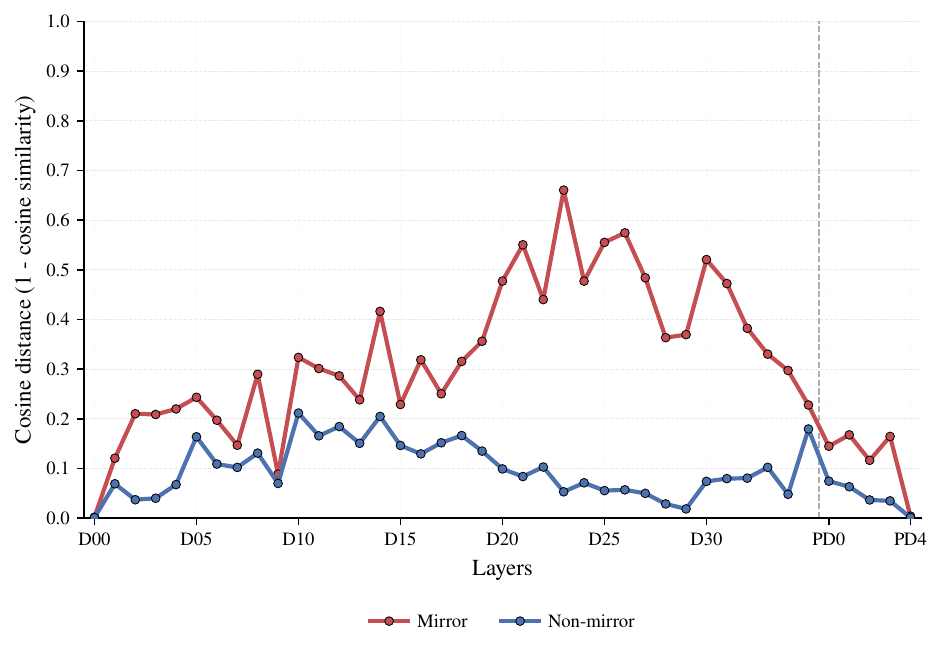}
  \caption{\textbf{Activation difference between the two passes.} Cosine distance between the activations of pass 1 and pass 2 for $\pi^3$ at each decoder layer (D) and each point-decoder layer (PD, right of the dashed line), averaged over the mirror and the non-mirror region.}
  \label{fig:supp_activation}
\end{figure}

\paragraph{Variation of layer activations in the two MirR3R passes.}
Figure~\ref{fig:supp_activation} compares the activations of the two passes, layer by layer, for MirR3R with $\pi^3$. For each decoder layer (D) and each point-decoder layer (PD), it shows the cosine distance ($1-$ cosine similarity) between the activations of pass 1 and pass 2, averaged over the mirror region and over the non-mirror region. In the non-mirror region, the distance stays low, below about $0.2$ in every layer, so the two passes process the non-mirror part of the image in nearly the same way. In the mirror region, the distance is higher in almost every layer. It rises through the decoder to a peak of about $0.66$ at D23, and then falls to about $0.15$ in the point-decoder layers. The two passes thus use different features in the mirror region, where the first pass predicts the transmitted layer and the second pass the mirror layer, and the same features outside the mirror.

\begin{figure*}[t]
  \centering
  \includegraphics[width=\linewidth]{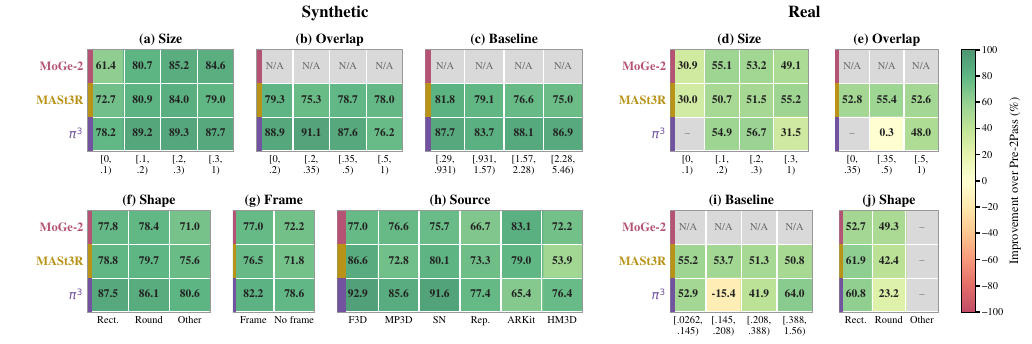}
  \caption{\textbf{Rel$_d$ improvement of MirR3R over Pre-2Pass across data subsets.} Improvement in percent, $100\times(\text{Pre-2Pass Rel}_d - \text{MirR3R Rel}_d)/\text{Pre-2Pass Rel}_d$, for subsets of MirRooms-Syn (left) and MirRooms-Real (right). N/A: not applicable. \textendash: no samples.}
  \label{fig:supp_heatmap}
\end{figure*}

\paragraph{Gains across data subsets.}
Figure~\ref{fig:supp_heatmap} breaks down the improvement of MirR3R over Pre-2Pass, the pretrained model with our two-pass inference and the ground-truth mirror mask but without fine-tuning, for MoGe-2, MASt3R and $\pi^3$. Each panel splits the test data of MirRooms-Syn (a--c, f--h) or MirRooms-Real (d, e, i, j) by one property. On MirRooms-Syn, the Rel$_d$ improvement is positive in every subset and ranges from $54\%$ to $93\%$. On MirRooms-Real it is positive in almost all subsets and ranges from $23\%$ to $64\%$. The two exceptions are both for $\pi^3$: the improvement is only $0.3\%$ in the overlap bin $[.35,.5)$ and is negative ($-15.4\%$) in the baseline bin $[.145,.208)$.

\paragraph{Mask source for all base models.}
Table~\ref{tab:supp_mask} extends Tab.~\ref{tab:mask_source} from MASt3R to MoGe-2 and $\pi^3$. We give the two-pass inference the ground-truth mask, a SAM~3 mask, or a DAM mask, and report the Chamfer distance of the combined pointmap. A predicted mask costs more than the ground truth on MirRooms-Syn, especially with SAM~3. Even so, MirR3R with SAM~3 stays far ahead of Pre-2Pass given the same mask on every base model ($0.095$ vs.\ $0.435$ for MoGe-2, $0.093$ vs.\ $0.214$ for MASt3R, $0.073$ vs.\ $0.324$ for $\pi^3$). On MirRooms-Real, DAM matches the ground truth within $0.001$ for all three models, and SAM~3 is worse by $4.2\%$ (MoGe-2), $5.4\%$ (MASt3R) and $17.9\%$ ($\pi^3$). For MASt3R on MirRooms-Real, the gap between SAM~3 and Pre-2Pass is small ($0.215$ vs.\ $0.240$).

\begin{table}[t]
  \centering
  \scriptsize
  \setlength{\tabcolsep}{4pt}
  \resizebox{\columnwidth}{!}{%
  \begin{tabular}{@{}l ccc ccc@{}}
    \toprule
    & \multicolumn{3}{c}{MirRooms-Syn} & \multicolumn{3}{c}{MirRooms-Real} \\
    \cmidrule(lr){2-4} \cmidrule(l){5-7}
    \makebox[9em][l]{Mask source} & Chamfer$\downarrow$ & Rel$_p$$\downarrow$ & NC$\uparrow$ & Chamfer$\downarrow$ & Rel$_p$$\downarrow$ & NC$\uparrow$ \\
    \midrule
    \multicolumn{1}{@{}l}{\makebox[0pt][l]{\emph{Monocular (MoGe-2)}}} \\
    \hspace{1em}Pre-2Pass \\
    \hspace{2em}Ground truth & \textbf{0.425} & \textbf{0.124} & \textbf{0.875} & \underline{1.011} & \textbf{0.890} & \textbf{0.807} \\
    \hspace{2em}SAM 3 & 0.435 & 0.128 & 0.869 & 1.016 & 0.903 & 0.788 \\
    \hspace{2em}DAM & \underline{0.429} & \underline{0.125} & \underline{0.874} & \textbf{1.010} & \textbf{0.890} & \underline{0.806} \\
    \hspace{1em}\textbf{MirR3R} \\
    \hspace{2em}Ground truth & \textbf{0.071} & \textbf{0.030} & \textbf{0.964} & \underline{0.236} & \underline{0.333} & \textbf{0.902} \\
    \hspace{2em}SAM 3 & 0.095 & 0.041 & 0.948 & 0.246 & 0.357 & 0.879 \\
    \hspace{2em}DAM & \underline{0.078} & \underline{0.033} & \underline{0.961} & \textbf{0.235} & \textbf{0.330} & \underline{0.901} \\
    \midrule
    \multicolumn{1}{@{}l}{\makebox[0pt][l]{\emph{Pair (MASt3R)}}} \\
    \hspace{1em}Pre-2Pass \\
    \hspace{2em}Ground truth & \textbf{0.190} & \textbf{0.091} & \textbf{0.868} & \textbf{0.227} & \textbf{0.395} & \textbf{0.789} \\
    \hspace{2em}SAM 3 & 0.214 & 0.103 & 0.852 & 0.240 & 0.427 & 0.758 \\
    \hspace{2em}DAM & \underline{0.196} & \underline{0.093} & \underline{0.864} & \underline{0.231} & \underline{0.400} & \underline{0.776} \\
    \hspace{1em}\textbf{MirR3R} \\
    \hspace{2em}Ground truth & \textbf{0.059} & \textbf{0.026} & \textbf{0.963} & \textbf{0.204} & \textbf{0.304} & \textbf{0.831} \\
    \hspace{2em}SAM 3 & 0.093 & 0.043 & 0.944 & 0.215 & 0.333 & 0.808 \\
    \hspace{2em}DAM & \underline{0.069} & \underline{0.030} & \underline{0.959} & \underline{0.205} & \underline{0.305} & \underline{0.829} \\
    \midrule
    \multicolumn{1}{@{}l}{\makebox[0pt][l]{\emph{Multi-view ($\pi^3$)}}} \\
    \hspace{1em}Pre-2Pass \\
    \hspace{2em}Ground truth & \textbf{0.297} & \textbf{0.089} & \textbf{0.870} & \textbf{0.487} & \underline{0.445} & \textbf{0.787} \\
    \hspace{2em}SAM 3 & 0.324 & 0.106 & 0.854 & 0.501 & 0.477 & 0.766 \\
    \hspace{2em}DAM & \underline{0.302} & \underline{0.091} & \underline{0.866} & \textbf{0.487} & \textbf{0.442} & \textbf{0.787} \\
    \hspace{1em}\textbf{MirR3R} \\
    \hspace{2em}Ground truth & \textbf{0.034} & \textbf{0.015} & \textbf{0.972} & \textbf{0.123} & \textbf{0.201} & \textbf{0.802} \\
    \hspace{2em}SAM 3 & 0.073 & 0.039 & 0.953 & 0.145 & 0.270 & 0.772 \\
    \hspace{2em}DAM & \underline{0.041} & \underline{0.019} & \underline{0.969} & \textbf{0.123} & \textbf{0.201} & \underline{0.801} \\
    \bottomrule
  \end{tabular}}
  \caption{\textbf{Effect of the mirror segmentation model for all base models.} Same setting as Tab.~\ref{tab:mask_source}, for MoGe-2, MASt3R and $\pi^3$. We run the two-pass inference with the ground-truth mask, a SAM~3 mask, or a DAM mask at test time, for the pretrained model (Pre-2Pass) and for MirR3R. We show the Combined points. Bold: best, underline: second best, within each block.}
  \label{tab:supp_mask}
\end{table}

\section{Additional Discussion}
\label{sec:supp_discussion}

\paragraph{Scope and limitations.}
\label{sec:supp_limitations}
MirR3R enables a new capability in feed-forward 3D models: recovering the mirror surface, transmitted, and reflected geometry from mirror pixels. We introduce a fine-tuning-based approach and, as a first step, demonstrate its effectiveness in indoor scenes. Fine-tuning can bias the model towards the distribution of the training data~\citep{kumar2022fine,wortsman2022robust,mukhoti2024fine,ranftl2022towards}. Consequently, fine-tuned models are expected to exhibit reduced performance in out-of-distribution settings, such as outdoor and object-centric scenes, as we demonstrate below. We then discuss how our method can be extended to general 3D reconstruction scenarios by accounting for imperfect reflectors and incorporating large-scale fine-tuning.

\paragraph{Outdoor and object-centric scenes.}
\begin{table}[t]
  \centering
  \scriptsize
  \setlength{\tabcolsep}{4pt}
  \resizebox{\columnwidth}{!}{%
  \begin{tabular}{@{}l ccc ccc@{}}
    \toprule
    & \multicolumn{3}{c}{DTU} & \multicolumn{3}{c}{ETH3D} \\
    \cmidrule(lr){2-4} \cmidrule(l){5-7}
    \makebox[9em][l]{Model} & Rel$_d$$\downarrow$ & $\delta_1$$\uparrow$ & RMSE$\downarrow$ & Rel$_d$$\downarrow$ & $\delta_1$$\uparrow$ & RMSE$\downarrow$ \\
    \midrule
    \multicolumn{1}{@{}l}{\makebox[0pt][l]{\emph{Monocular (MoGe-2)}}} \\
    \hspace{1em}Pretrained & 0.033 & 0.989 & 34.436 & 0.033 & 0.988 & 0.397 \\
    \hspace{1em}MirR3R + Pre ($\alpha{=}0.2$) & 0.031 & 0.990 & 33.305 & 0.032 & 0.987 & 0.397 \\
    \hspace{1em}MirR3R + Pre ($\alpha{=}0.3$) & 0.031 & 0.990 & 32.882 & 0.032 & 0.986 & 0.399 \\
    \hspace{1em}\textbf{MirR3R} & 0.029 & 0.990 & 31.711 & 0.034 & 0.980 & 0.426 \\
    \hspace{1em}FT-Tran & 0.028 & 0.991 & 31.006 & 0.035 & 0.982 & 0.433 \\
    \hspace{1em}FT-Mirror & 0.034 & 0.986 & 35.110 & 0.039 & 0.975 & 0.561 \\
    \midrule
    \multicolumn{1}{@{}l}{\makebox[0pt][l]{\emph{Pair (MASt3R)}}} \\
    \hspace{1em}Pretrained & 0.034 & 0.986 & 34.342 & 0.053 & 0.971 & 0.541 \\
    \hspace{1em}MirR3R + Pre ($\alpha{=}0.2$) & 0.030 & 0.989 & 31.170 & 0.045 & 0.977 & 0.483 \\
    \hspace{1em}MirR3R + Pre ($\alpha{=}0.3$) & 0.030 & 0.989 & 31.098 & 0.045 & 0.978 & 0.477 \\
    \hspace{1em}\textbf{MirR3R} & 0.036 & 0.982 & 39.508 & 0.055 & 0.961 & 0.613 \\
    \hspace{1em}FT-Tran & 0.033 & 0.986 & 36.554 & 0.054 & 0.964 & 0.594 \\
    \hspace{1em}FT-Mirror & 0.058 & 0.957 & 56.725 & 0.074 & 0.924 & 0.912 \\
    \midrule
    \multicolumn{1}{@{}l}{\makebox[0pt][l]{\emph{Multi-view ($\pi^3$)}}} \\
    \hspace{1em}Pretrained & 0.009 & 0.993 & 15.716 & 0.021 & 0.996 & 0.259 \\
    \hspace{1em}MirR3R + Pre ($\alpha{=}0.2$) & 0.010 & 0.993 & 16.232 & 0.020 & 0.999 & 0.191 \\
    \hspace{1em}MirR3R + Pre ($\alpha{=}0.3$) & 0.011 & 0.993 & 16.735 & 0.022 & 0.998 & 0.200 \\
    \hspace{1em}\textbf{MirR3R} & 0.015 & 0.992 & 21.307 & 0.032 & 0.981 & 0.432 \\
    \hspace{1em}FT-Tran & 0.015 & 0.992 & 20.398 & 0.032 & 0.982 & 0.417 \\
    \hspace{1em}FT-Mirror & 0.014 & 0.992 & 19.934 & 0.034 & 0.982 & 0.399 \\
    \bottomrule
  \end{tabular}}
  \caption{\textbf{Depth evaluation on object-centric (DTU) and outdoor (ETH3D) scenes.} By fine-tuning on the indoor scene dataset MirRooms-Syn, both the two-pass inference (MirR3R) and single-target models (FT-Tran, FT-Mirror) perform comparably (MoGe-2) or worse than (MASt3R, $\pi^3$) the pretrained models on out-of-distribution scenes. MirR3R + Pre is the weight interpolation $\theta_\alpha=(1-\alpha)\,\theta_{\text{pre}}+\alpha\,\theta_{\text{MirR3R}}$ between the pretrained model and MirR3R (Fig.~\ref{fig:supp_interp}).}
  \label{tab:supp_ood}
\end{table}

We evaluate the fine-tuned models, MirR3R (Ours), FT-Tran, and FT-Mirror on ETH3D~\citep{schops2017eth3d}, comprising outdoor scenes, and DTU~\citep{jensen2014dtu}, containing object-centric scenes (Tab.~\ref{tab:supp_ood}). These models perform comparably to (MoGe-2 base) or worse than (MASt3R and $\pi^3$) the pretrained models on these out-of-distribution settings. The single-target baselines FT-Tran and FT-Mirror show a similar shift in performance to our two-pass inference MirR3R, suggesting this may be an effect of focused fine-tuning on indoor scenes. Interpolating the weights of the pretrained model and MirR3R (MirR3R + Pre, $\alpha=0.2$--$0.3$; Fig.~\ref{fig:supp_interp}) largely removes this loss: its Rel$_d$ is at or below that of the pretrained model for MoGe-2 and MASt3R on both datasets, and within $0.002$ of it for $\pi^3$.

\paragraph{Toward general reflection-aware reconstruction.}
\label{sec:supp_future}
We demonstrate MirR3R on indoor scenes because planar mirrors are common there; perfect specular reflections can be directly modeled (Eq.~\ref{eq:reflect}), and the ground-truth mirror plane and mask can be obtained, as in our MirRooms dataset. Our approach can be extended to more unstructured 3D reconstruction domains by handling imperfect reflectors: glossy and curved objects in object-centric scenes~\citep{verbin2024ref,nero_siggraph2023}, and glass windows in outdoor scenes, which both transmit and reflect. This would require handling the geometry of rough reflections and refraction and incorporating such reflectors in synthetic data generation. In addition, large-scale fine-tuning that incorporates general scene data~\citep{lu2025align3r,dark3r_cvpr2026} or updates only part of the network~\citep{monst3r_iclr2025,lu2025lora3d,ren2025fin3r} could retain the general reconstruction ability of the pretrained feed-forward models, while enabling reflection awareness.

\end{document}